\documentclass{article}
\usepackage[preprint]{neurips_2026}
\usepackage[utf8]{inputenc} % allow utf-8 input
\usepackage[T1]{fontenc}    % use 8-bit T1 fonts
\usepackage{hyperref}       % hyperlinks
\usepackage{url}            % simple URL typesetting
\usepackage{booktabs}       % professional-quality tables
\usepackage{amsfonts}       % blackboard math symbols
\usepackage{nicefrac}       % compact symbols for 1/2, etc.
\usepackage{microtype}      % microtypography
\usepackage{xcolor}         % colors
\usepackage{adjustbox}

\usepackage{amsmath}    % Advanced math typesetting
\usepackage{amssymb}    % Math symbols (e.g., \mathbb)
\usepackage{amsthm}     % Theorems, definitions, proofs
\usepackage{mathtools}  % Extensions to amsmath (fixes bugs, adds tools)
\usepackage{bm}         % Bold math symbols (\bm{x})
\usepackage{physics}    % Handy shortcuts for physics (differentials, vectors)
\usepackage{algorithm}
\usepackage{algpseudocode}
\usepackage{booktabs}
\usepackage{multicol}
\usepackage{multirow}

\title{Iterative Physics-Informed Corrections for PDE Solving}

\author{
  Jin~Wu\footnotemark[1] \\
  Graduate Group of Applied Mathematics and Computational Science\\
  University of Pennsylvania \\
  Philadelphia, PA, 19104
  \texttt{jinwu@sas.upenn.edu} \\
  \And
  Xinquan~Huang\thanks{Equal contribution}\\
  Institute of Computational Mechanics × AI, Fudan University, Shanghai, China \\
  Department of Mechanical Engineering and Applied Mechanics \\
  University of Pennsylvania \\
  Philadelphia, PA, 19104 \\
  \texttt{huangxq@fudan.edu.cn} \\
  \And Paris~Perdikaris\\
  Department of Mechanical Engineering and Applied Mechanics \\
  University of Pennsylvania \\
  Philadelphia, PA, 19104 \\
  \texttt{pgp@engineering.upenn.edu} \\
}

\newcommand{\R}{\mathbb{R}} % Real numbers
\def\0{{\mathbb 0}}

\def\R{{\mathbb R}}

\def\curlyL{{\mathcal L}}

\def\curlyR{{\mathcal R}}

\begin{document}

\maketitle

\begin{abstract}

Conventional single-stage physics-informed neural solvers approximate solutions to partial differential equations (PDEs) by directly optimizing a neural representation of the solution field.
For challenging PDEs, however, this direct optimization can be difficult. 
We introduce Iterative Physics-informed Corrections (IterCorr), which constructs the solution through a sequence of refinement stages.
At each stage, a corrector predicts an additive update conditioned on the current solution estimate and is trained using the governing residual. 
To regularize correction learning, we introduce annealed perturbations to the current solution estimate. 
Across four PDE benchmarks and four neural backbones, IterCorr achieves lower mean relative $L_2$ errors than single-stage physics-informed baselines trained with the same number of gradient updates.
Ablation studies identify iterative corrections as the primary source of the improvement, with annealed perturbations providing additional regularization benefits.

\end{abstract}

\section{Introduction}

Partial differential equations (PDEs) provide a fundamental description of physical systems across science and engineering, including fluid dynamics, electromagnetics, and quantum mechanics \cite{evans2022partial, strauss2007partial, ames2014numerical}.
Classical numerical methods, such as finite element and finite difference methods, provide reliable tools for solving PDEs \cite{brenner2008mathematical, leveque2007finite}, but their computational cost can grow rapidly with resolution and problem dimension \cite{han2018solving, sirignano2018dgm}. 
Physics-informed neural PDE solvers offer an alternative by representing the solution with a neural network and enforcing the governing equations through residual-based objectives, without requiring paired solution data \cite{lagaris1998artificial, raissi2019physics, yu2018deep, karniadakis2021physics}. 
Most existing approaches, however, directly parameterize and optimize the complete solution field in a single stage. 
For nonlinear, multiscale, high-order, or highly oscillatory PDEs, learning such a global solution representation can be difficult \cite{wang2022and, krishnapriyan2021characterizing, wang2021understanding}. 
This raises a natural question: rather than learning the entire solution at once, can we improve the solution accuracy by constructing it in stages?

One way to do so is through iterative refinement. 
Starting from an imperfect estimate of the solution, one can learn to update the current state to  reduce the remaining physical residual, thereby decomposing the construction of the global solution into a sequence of correction steps. 
This perspective is closely related to classical iterative solvers, which update an evolving approximation through residual-reducing steps.
In a physics-informed setting, the updates can be represented by a neural model and learned directly from the governing equations, without access to ground-truth solutions.
Building on this idea, we introduce \textbf{Iter}ative Physics-informed \textbf{Corr}ection(IterCorr), a framework that constructs PDE solutions through state-dependent additive corrections.
At each stage, a corrector takes the current solution estimate as input and predicts an update that is optimized using the governing residual.
We also perturb the current solution estimate with progressively decreasing noise levels to regularize correction learning.

Our contributions are as follows:
\begin{itemize}
\item We introduce IterCorr, a physics-informed framework that constructs PDE solutions through a sequence of state-dependent additive corrections. Each correction is learned directly from the residual of the evolving solution, without paired solution data.

\item We provide complementary interpretations of the refinement process. A local linearization connects the correction objective to a Levenberg--Marquardt-type residual-reducing update.
An analysis of noisy-input training further shows how annealed perturbations can gradually relax sensitivity regularization and encourage strong-to-weak correction learning, with coarse-to-fine behavior under suitable modal structure.

\item We evaluate IterCorr on four PDE benchmarks spanning elliptic, nonlinear, dispersive, and chaotic dynamics, using FNO, U-Net, CViT, and MLP backbones. 
Under matched gradient-update budgets, IterCorr yields lower mean relative $L_2$ errors than single-stage physics-informed baselines across all 16 tested PDE-backbone combinations. 
Ablation studies show that additive correction prediction is central to the improvement, while annealed perturbations provide additional  regularization benefit. Experiments with automatic-differentiation residuals further demonstrate that IterCorr is not restricted to fixed-grid residual formulations.  

\end{itemize}

\section{Related Work}

\subsection{Multistage Correction and learned iterative PDE solvers}

A growing line of work constructs neural PDE solutions through sequential refinement rather than a single global fit. 
Stacked PINNs \cite{howard2023stacked} train a chain of models where the output of one stage is given to the next stage as a low-fidelity input. 
Two-stage iterative PINNs \cite{song2024two} first fit an initial-value approximation and then continue learning under physics constraints. 
Multistage PINNs have also been used to add coupled physics step by step in multiphysics systems \cite{khadijeh2025multistage} and to resolve dispersive shock waves through physics-guided staged refinement \cite{yuan2024physics}. 
More recently, ScalePINN \cite{chiu2026scale} further adds a sequential correction term to the PINN loss, which we also adopt during the training for the KS benchmark. 
Multi-stage neural networks (MSNNs) \cite{wang2024multi} train a new network at each stage to fit the residual left by the previous stages, thereby mitigating spectral bias and driving the error toward machine precision, including in the PINN setting. 
In the main IterCorr formulation, the corrector takes the current solution state as input and predicts a correction field.
For a controlled comparison with MSNN, we also use a coordinate-based stage-wise variant of IterCorr in which each correction network is conditioned on the current solution state. More details are provided in Appendix~\ref{app: msnn}.

Conditioning on the current approximation also connects our method to learned iterative solvers, including neural iterators derived from classical stationary methods \cite{hsieh2019learning} and correction networks trained through differentiable numerical solvers \cite{um2020solver}. 
These methods map a current estimate to an improved one, but they typically rely on ground-truth data or retain a classical solver in the computational loop, whereas IterCorr optimizes the correction network for a single prescribed PDE using only its governing residual and boundary or initial conditions. 
Residual ideas have also been used within single-stage PINNs through residual connections, residual-based attention, and residual splitting \cite{wang2024piratenets, cooley2024hyrespinns, guo2025resnet, anagnostopoulos2024residual, cao2025adaptive}. These methods improve the architecture or optimization of a single solution representation, whereas IterCorr explicitly maintains an evolving solution approximation and learns a sequence of updates to it.

\subsection{Diffusion-Based PDE Methods and Self-Diffusion}

Diffusion models transform a noisy state toward a target through a sequence of denoising steps at decreasing noise levels \cite{ho2020denoising, song2020denoising}. 
This noisy-to-clean process has been adapted to a range of PDE-related tasks, including field reconstruction, inverse problems, operator learning, and temporal prediction \cite{huang2024diffusionpde, yao2025guided, wang2025fundiff, shu2023physics, lippe2023pde}. 
Most of these methods train a denoising or generative model from simulated PDE data and then use the trained model for inference or sampling.
IterCorr follows a different training setting: it does not use paired solution data or a pretrained denoiser. Instead, the correction model is optimized during the refinement process itself using the governing equations and boundary or initial conditions.

Our use of annealed perturbations is most directly related to self-diffusion \cite{luo2025self}. 
Self-diffusion solves inverse problems through an instance-specific iterative process in which noise is added to the current estimate and a randomly initialized denoiser is repeatedly optimized using the residual of the inverse-problem constraint, without a pretrained generative prior.
IterCorr adopts a similar instance-specific perturb-and-refine strategy for PDE solving, but learns additive corrections from the governing residual. 
During refinement, the perturbation scale is gradually reduced across stages to regularize correction learning.

\section{Methodology}
\label{sec: methodology}

\paragraph{Problem Setup.}
We consider a PDE defined over a spatial domain $\bm{x}\in \Omega$ with the general form:
\begin{align}
    \mathcal{F}(u(\bm{x})) &= 0, \bm{x} \in \Omega \\
    \mathcal{B}(u(\bm{x})) &= 0, \bm{x} \in \partial\Omega, 
\end{align}
where $\mathcal{F}$ denotes the differential operator, and $\mathcal{B}$ denotes the boundary operator, which may impose Dirichlet, Neumann, Robin, or periodic boundary conditions. 
In this work, the objective is to solve the prescribed PDE problem with fixed governing equations and boundary/initial conditions, and $u$ denotes the corresponding target solution. 
For time-dependent problems, $\bm{x}$ denotes the space-time coordinate and $\Omega$ the space-time domain. The initial condition is included among the constraints represented by the boundary conditions.
To provide a unified measure of the discrepancy between the candidate solution and the physical constraints, we define a composite residual operator $\mathcal{R}(u)$ as:
\begin{align*}
    \mathcal{R}(u(\bm{x})):= 
    \begin{bmatrix}
    \sqrt{\bm{\lambda_{r}}}\mathcal{F}[u(\bm{x})] \\
\sqrt{\bm{\lambda}_{b}}\mathcal{B}[u(\bm{x})]
    \end{bmatrix},
\end{align*}
and the residual energy
\begin{align}
    E(u) = \frac{1}{2}\|\mathcal{R}(u)\|^2.
\end{align}
Here, $\bm{\lambda}_r$ and $\bm{\lambda}_{b}$ are fixed nonnegative weights that balance the PDE and boundary residual terms, and the norm is the discrete norm associated with the chosen discretization. 
At the continuous level, the exact solution is a zero-residual minimizer of $E$. 
In practice, the discretized residual and the restricted neural
representation determine how closely this minimum can be attained.

\paragraph{Correction-based Refinement.} 

Rather than fitting the complete solution field in a single optimization stage, IterCorr constructs a sequence of approximations $u_0, \dots, u_T$ through state-dependent additive corrections. 
Starting from an initial approximation $u_0$, each outer stage refines the current iterate $u_m$ using a neural corrector. 
At stage $m$, we sample a perturbation
\begin{align}
    \epsilon_m \sim \mathcal{N}(0, \Sigma),
\end{align}
and construct the perturbed state
\begin{align}
    \tilde{u}_m = u_m + \sigma_m \epsilon_m.
\end{align}
Here, $\Sigma$ specifies the covariance of the perturbation, and the perturbation scale $\sigma_m$ decreases across refinement stages. Conditioned on $\tilde{u}_m$, the corrector predicts an additive update
\begin{align}
    \delta u_m = D_{\theta}(\tilde{u}_m).
\end{align}
Predicting a correction helps the network use the current iterate. 
If the network directly predicts the full solution, its input changes from one stage to the next, but the desired output $u^{\star}$ remains the same. 
The network may therefore learn to produce similar outputs for different inputs and become less sensitive to the current iterate.
With correction prediction, the correction needed to reach the exact solution is $\delta u = u^{\star} - u_m$. As $u_m$ changes, the required correction also changes. This encourages the network to remain sensitive to its input and learn an update that depends on the current solution estimate. 

During $K$ inner optimization steps, $u_m$ and $\tilde{u}_m$ remain fixed, and only the corrector parameters are updated to optimize
\begin{align}
\label{eq:objective loss}
     \mathcal{L}_m(\theta) = E(u_m +  D_{\theta}(\tilde{u}_m)) + \lambda \|D_{\theta}(\tilde{u}_m)\|_2^2.
\end{align}
The first term evaluates the physical residual after applying the predicted correction to the current iterate, while the second term regularizes the correction magnitude.
Here, $\lambda \geq 0$ denotes the correction-regularization weight.

Let $\theta_m$ denote the corrector parameters after the $K$ inner optimization steps.
The solution estimate is then updated using the same perturbed state:
\begin{align}
    u_{m+1} = u_m + \omega D_{\theta_m}(\tilde{u}_m),
\end{align}
where $0 < \omega \leq 1$ is a damping factor that controls the magnitude of the applied correction and reduces the risk of divergence caused by inaccurate updates. We use $\omega = 1$ in all experiments.

\begin{figure}
    \centering
    \includegraphics[width=1.0\linewidth]{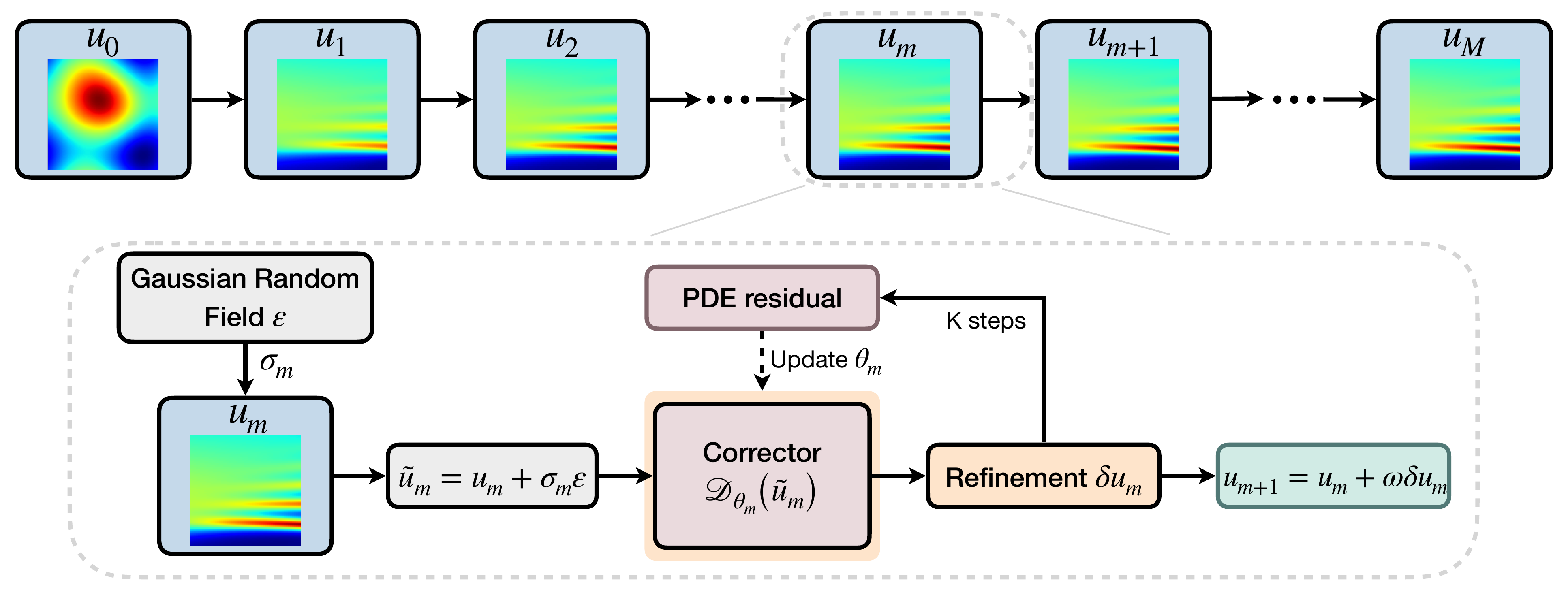}
    \caption{Overview of IterCorr. At each refinement stage, the current approximation is perturbed and passed to a correction model (corrector), whose additive update is optimized through the residual energy of the corrected iterate.}
    \label{fig: SD_pipeline}
\end{figure}

Although the predicted correction depends on the perturbed input, the perturbation itself is not directly accumulated in the solution sequence. Unless otherwise specified, $\theta_m$ is carried forward to initialize the corrector at stage $m+1$. The complete procedure is summarized in Algorithm~\ref{alg: self-diffusion} and illustrated in Figure~\ref{fig: SD_pipeline}.

The correction objective in Eq.~\eqref{eq:objective loss} is related to a regularized Gauss–Newton, or Levenberg–Marquardt (LM), subproblem \cite{nocedal2006numerical}.
Let $J_m$ denote the Jacobian of the residual operator at $u_m$. After linearizing the residual as 
\begin{align}
    \curlyR(u_m + \delta u) \approx \mathcal{R}(u_m) + J_m \delta u,
\end{align}
and treating $\delta u$ as an unconstrained correction field, the correction-based objective yields
\begin{align*}
    \frac{1}{2} \|J_m\delta u + \mathcal{R}(u_m)\|_2^2 + \lambda \|\delta u\|_2^2,
\end{align*}
whose minimizer satisfies
\begin{align}
    (J_m^TJ_m + 2\lambda I)\delta u = - J_m^T \curlyR(u_m).
\end{align}
This equation is the normal equation for the unconstrained regularized Gauss–Newton subproblem. 
It provides a local interpretation of the correction objective and a neural corrector optimized for a finite number of steps need not attain this solution.

\begin{algorithm}
\caption{IterCorr: Iterative Physics-Informed Corrections}
\label{alg: self-diffusion}
\begin{algorithmic}
\State  \textbf{Require}: initial approximation $u_0$; number of outer stages $T$; number of inner steps $K$; noise scales $\{\sigma_m\}_{m=0}^{T-1}$; damping factor $\omega$; correction penalty $\lambda$; residual operator $R$; correction network $D_{\theta}$.
Initialize the correction-network parameters $\theta$.

\For{$m =0, \dots,T-1$} 
    \State Sample a stage-wise perturbation
    \begin{align*}
        \epsilon_m \sim \mathcal{N}(0, \Sigma).
    \end{align*}
    \State Construct the noisy network input
    \begin{align*}
        \tilde{u}_m = u_m + \sigma_m \epsilon_m.
    \end{align*}
    \For{$k = 1,\dots, K$}
        \State Compute $\delta u_m = D_{\theta}(\tilde{u}_m)$.
        \State Update $\theta$ by minimizing
        \begin{align*}
            E(u_m + \delta u_m) + \lambda \|\delta u_m\|_2^2.
        \end{align*}
    \EndFor
\State  Set $u_{m+1} = u_m + \omega D_{\theta}(\tilde{u}_m)$.
\EndFor
\State \textbf{Return} $u_T$
\end{algorithmic}
\end{algorithm}

\paragraph{Noise-induced Sensitivity Regularization}
To regularize the stage-wise correction map, we perturb the current iterate using a decreasing noise schedule $\{\sigma_m\}_{m=0}^{T-1}$:
\begin{align}
    \tilde{u}_m = u_m + \sigma_m \epsilon_m, \quad \epsilon_m \sim \mathcal{N}(0, \Sigma),
\end{align}
where $\Sigma$ denotes the covariance of the perturbation. The choice $\Sigma = I$ corresponds to i.i.d. Gaussian noise, while a non-diagonal $\Sigma$ can represent spatially correlated Gaussian random fields.
For a fixed stage $m$, define the refined field and its residual by
\begin{align}
    F_{\theta}(v; u_m) = u_m + D_{\theta}(v), \quad q_{\theta}(v; u_m) = R(F_{\theta}(v; u_m)).
\end{align}
% The residual component of the noisy training objective can then be written as
Algorithm~\ref{alg: self-diffusion} samples one perturbation at each stage and keeps it fixed during the inner optimization. To characterize its average effect, we analyze the following idealized objective over possible perturbations. 
\begin{align}
    \curlyL_{\sigma_m}(\theta; u_m) = \frac{1}{2}\mathbb{E}_{\epsilon} \left[\|q_{\theta}(u_m + \sigma_m \epsilon; u_m) \|_2^2\right].
\end{align}
A second-order expansion with respect to the perturbed input gives
\begin{align}
    \curlyL_{\sigma_m}(\theta, u_m) = \curlyL_0(\theta; u_m) + \frac{\sigma_m^2}{2} \| J_q(u_m)\Sigma^{1/2}\|_F^2 + \frac{\sigma_m^2}{2} \sum_i q_{\theta,i}(u_m; u_m)\Tr(H_{q_i}\Sigma) + o(\sigma_m^2),
\end{align}
where $J_q$ is the Jacobian of the corrected residual to the perturbed input, $q_{\theta, i}$ is the $i$-th component of the corrected residual, and $H_{q_i}$ is the Hessian of its $i$-th component. When the corrected residual map is locally affine, or when the residual-weighted curvature is small, as assumed in a local Gauss-Newton approximation, the expansion reduces to
\begin{align}
\label{eq: noise_reg}
    \curlyL_{\sigma_m}(\theta; u_m) \approx \curlyL_0(\theta; u_m) + \frac{\sigma_m^2}{2}\|J_q(u_m)\Sigma^{1/2}\|_F^2.
\end{align}
Under the noise-averaged objective, Equation~\ref{eq: noise_reg} shows that noisy-input training penalizes refinement maps whose residual-reducing behavior is highly sensitive to the current iterate. Large noise levels impose a stronger sensitivity penalty and encourage the model to learn updates that remain effective over a wider neighborhood of the current state. As the noise level decreases, this regularization is gradually relaxed, allowing the model to learn components that require a more precise dependence on the input.

We next explain why we use a decreasing noise schedule instead of a constant or increasing schedule. With an increasing schedule, sensitivity regularization becomes stronger in later stages, making it harder for the corrector to learn less prominent features. A constant noise creates a trade-off. If the scale is large, it prevents the network from learning less prominent features in later stages. If the scale is small, the regularization remains weak during the entire training process. A decreasing scale avoids both problems by providing stronger regularization in the early stages and gradually relaxing it as the solution is refined. A more detailed modal analysis and a controlled comparison of different noise schedules are provided in Appendix~\ref{app: modal experiment}.

\section{Results}
\label{sec: results}

We evaluate IterCorr on four PDE benchmarks: the two-dimensional Poisson equation, Darcy flow with discontinuous coefficients, the Korteweg-de Vries (KdV) equation, and the Kuramoto-Sivashinsky (KS) equation. These benchmarks cover elliptic and time-dependent problems, smooth and heterogeneous solution structures, nonlinear dynamics, and differential operators of different orders.

The PDEs considered here can be solved efficiently using classical numerical methods. The periodic Poisson problem can be solved to machine precision using an FFT-based spectral solver, while the reference solutions for KS and KdV are computed using ETDRK4. For these problems, classical solvers are substantially faster and more accurate than the neural approaches considered here. Our aim is not to replace these solvers, but to use the benchmarks as controlled test cases for evaluating whether iterative correction improves residual-based neural optimization. 

To examine the dependence of the proposed training strategy on network architecture, we consider four backbones: FNO, U-Net, CViT, and MLP. 
In the main experiments, the models are evaluated on fixed discretization grids, and the physics losses are computed using finite-difference or spectral differentiation. Architecture details and hyperparameter settings are provided in Appendix~\ref{app: neural_architecture}.

\paragraph{Equal-budget baseline.} We compare IterCorr with a single-stage physics-informed baseline using the same neural backbone, optimizer, and total number of gradient updates. The baseline directly parameterizes the complete solution, rather than learning a sequence of additive corrections to the current approximation. It minimizes the corresponding physics-informed objective throughout training without outer refinement stages or noise-conditioned inputs. If IterCorr uses $T$ outer stages and $K$ inner optimization steps per stage, the baseline is trained for $T\times K$ gradient updates. PDE-specific training techniques, including temporal curriculum learning, causal weighting, and Scale-PINN losses, are applied identically to both methods whenever used. This setup isolates the effect of staged correction learning while keeping the overall optimization budget and auxiliary training techniques unchanged. We additionally compare wall-clock training times under matched gradient-update budgets in Appendix~\ref{sec:wall_clocl}

\paragraph{Free-field baseline.}
In the fixed-grid experiments, IterCorr stores the current solution directly on the discretization grid. This raises a natural question: does the improvement of IterCorr arise from the learned iterative corrections, or simply from the ability to update a freely represented grid field? To distinguish between these two possibilities, we introduce a free-field baseline that removes the neural network and treats the discretized solution values as independent optimization variables. Its objective is:
\begin{align}
    \min_{u \in \R^N} E(u),
\end{align}
where $N$ is the total number of grid values and $E$ is the same residual energy used in the neural baselines and IterCorr. We optimize $u$ using Adam and consider two settings. The matched-update setting uses the same total number of gradient updates as the corresponding IterCorr experiment. Because each free-field update is faster than an update of any of the four neural backbones in our implementation, we also include an extended-update setting with at least ten times as many updates. 
% The benchmark-specific update counts and optimization settings are provided in Appendix~\ref{app: training_protocol}.

Table~\ref{tab: all results} shows that, even with extended optimization, the free-field baseline does not outperform most IterCorr configurations. Thus, the improvement of IterCorr cannot be attributed solely to directly storing and updating the solution on the grid; the learned correction plays an important role. 

\subsection{Main Results}
Table~\ref{tab: all results} reports the relative $L^2$ errors of the equal-budget baseline and IterCorr across the four PDE benchmarks and four neural backbones. IterCorr achieves lower error in every reported setting, although the magnitude of improvement varies across equations and architectures. The following paragraphs describe the individual benchmark settings and the corresponding qualitative results. 

% start of new table
\begin{table*}[t]
    \centering
    \caption{
        Relative $L^2$ errors obtained with different neural backbones and
        training methods on four PDE benchmarks.
        Neural-network results are reported as the mean $\pm$ standard
        deviation over five random seeds.
        The free-field baseline uses a fixed initialization and full-grid
        optimization and is therefore reported from a single deterministic run.
        Lower is better.
    }
    \label{tab:main_results}
    \small
    \setlength{\tabcolsep}{4pt}
    \renewcommand{\arraystretch}{1.15}

    % \begin{tabular}{llcccc}
    \begin{adjustbox}{max width=\textwidth}
    \begin{tabular}{@{}llcccc@{}}
        \toprule
        \multirow{2}{*}{Representation}
        & \multirow{2}{*}{Training method}
        & \multicolumn{4}{c}{PDE benchmark} \\
        \cmidrule(lr){3-6}
        & & Poisson & Darcy & KS & KdV \\
        \midrule

        \multirow{2}{*}{FNO}
        & Baseline
        & $(8.83 \pm 4.25)\times 10^{-4}$
        & $(9.15 \pm 5.65)\times 10^{-4}$
        & $(9.20 \pm 0.093)\times 10^{-1}$
        & $(2.84 \pm 0.69)\times 10^{-2}$ \\
        & IterCorr
        & $(1.04 \pm 0.59)\times 10^{-5}$
        & $(8.70 \pm 3.91)\times 10^{-5}$
        & $(1.05\pm 0.32)\times 10^{-2}$
        & $(2.64 \pm 0.218)\times 10^{-3}$ \\
        \addlinespace

        \multirow{2}{*}{U-Net}
        & Baseline
        & $(4.25 \pm 1.42)\times 10^{-4}$
        & $(9.86\pm 5.66) \times 10^{-5}$
        & $1.19 \pm 0.074$
        & $(5.95 \pm 0.50)\times 10^{-1}$ \\
        & IterCorr
        & $(2.51 \pm 1.02)\times 10^{-4}$
        & $(1.33 \pm 0.83) \times 10^{-5}$
        & $(3.42\pm 1.28) \times 10^{-2}$
        & $(2.22 \pm 0.50)\times 10^{-3}$ \\
        \addlinespace

        \multirow{2}{*}{MLP}
        & Baseline
        & $(1.78 \pm 0.33)\times 10^{-3}$
        & $(8.02 \pm 1.19) \times 10^{-4}$
        & $1.04 \pm 0.084$
        & $(2.48 \pm 0.33) \times 10^{-1}$ \\
        & IterCorr
        & $(1.37 \pm 0.36)\times 10^{-6}$
        & $(1.17 \pm 0.26)\times10^{-4}$
        & $(3.19 \pm 0.96)\times 10^{-2}$
        & $(3.12 \pm 1.09) \times 10^{-2}$ \\
        \addlinespace

        \multirow{2}{*}{CViT}
        & Baseline
        & $(2.88 \pm 0.56)\times 10^{-3}$
        & $(9.72 \pm 5.77)\times 10^{-4}$
        & $1.22 \pm 0.073$
        & $(1.77\pm 0.47)\times 10^{-1}$ \\
        & IterCorr
        & $(2.17 \pm 2.73)\times 10^{-6}$
        & $(2.34 \pm 1.96) \times 10^{-5}$
        & $(1.02 \pm 0.69) \times 10^{-1}$
        & $(1.66 \pm 0.97)\times 10^{-2}$ \\

        \midrule

        \multirow{2}{*}{Free field}
        & Matched updates
        & $8.92 \times 10^{-1}$ & $9.49\times 10^{-1}$ & $8.28 \times 10^{-1}$ & $7.17\times 10^{-1}$ \\
        & Extended updates.
        & $1.08 \times 10^{-2}$ & $2.01\times 10^{-1}$ & $7.70 \times 10^{-1}$ & $6.58 \times 10^{-1}$\\

        \bottomrule
    \end{tabular}
    \end{adjustbox}
    \label{tab: all results}
\end{table*}

%end of new table

\paragraph{2D Poisson's equation.} We first consider the two-dimensional Poisson equation on $\Omega = [0, 1]^2$ with periodic boundary conditions and a zero-mean constraint:
\begin{align}
    -\Delta u(x, y) &= f(x, y) \quad (x,y) \in \Omega \\
    \int_{\Omega} u(x,y) dxdy &= 0
\end{align}
The forcing term is constructed from the analytic solution
\begin{align}
u_{gt}(x, y) = \sin(4 \pi x)\sin(2 \pi y) + \frac{1}{16}\sin(16\pi x)\sin(64\pi y),
\end{align}
which contains components at substantially different spatial frequencies.

\begin{figure}
    \centering
    \includegraphics[width=1.0\linewidth]{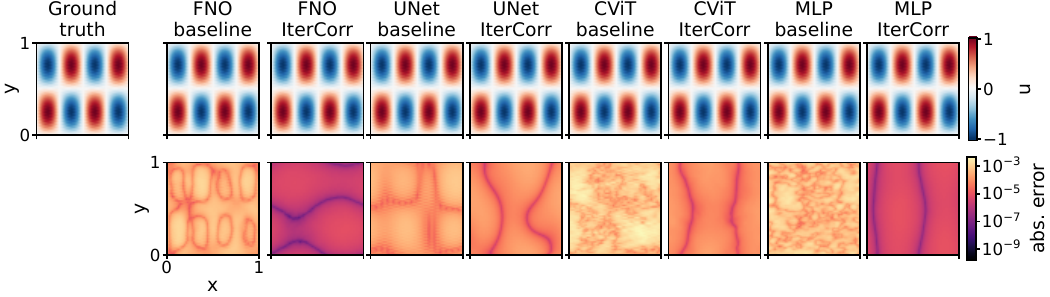}
    \caption{Poisson equation results using FNO, U-Net, CViT and MLP. The top row shows the reference solution and model predictions, and the bottom row shows the corresponding pointwise absolute errors on a logarithmic scale.}
    \label{fig: poisson_all_error_pred}
\end{figure}

As illustrated in Table~\ref{tab: all results}, IterCorr improves the final accuracy for all four backbones, with particularly large reductions for CViT, FNO, and MLP. Figure~\ref{fig: poisson_all_error_pred} provides the corresponding qualitative comparison for all four backbones. The predictions of IterCorr more accurately reproduce the reference solution and yield smaller point-wise errors than their equal-budget baseline counterparts.

\paragraph{Darcy's Flow.} We next consider the two-dimensional steady-state Darcy flow equation on the unit square $\Omega = (0, 1)^2$:

\begin{align}
    -\nabla \cdot (a(x) \nabla u(x)) = f(x) \quad x \in \Omega, \\
    u(x) = 0 \quad x\in \partial \Omega,
\end{align}
where $a \in L^{\infty}(\Omega; \R_{+})$ is a piecewise-constant coefficient and $f =1$. The discontinuous coefficient introduces sharp spatial variations in the differential operator and provides a heterogeneous elliptic benchmark. 

To impose the homogeneous Dirichlet condition exactly, we multiply the network output by the mask
\begin{align}
    m(x, y) = \sin(\pi x)\sin(\pi y).
\end{align}
We additionally scale the network output to reduce the magnitude imbalance between the two sides of the governing equation.

\begin{figure}
    \centering
    \includegraphics[width=1.0\linewidth]{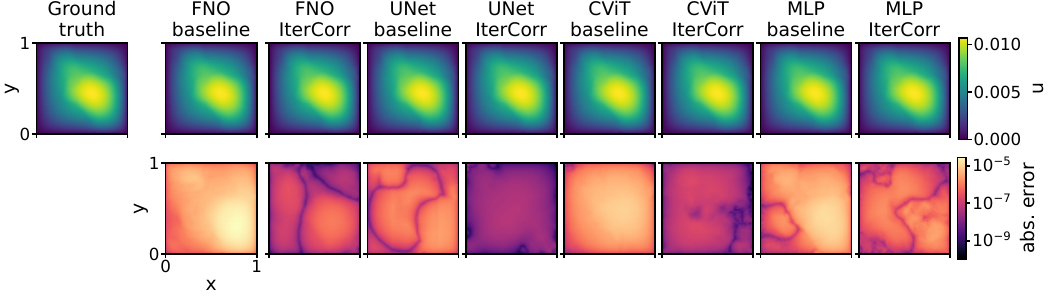}
    \caption{Darcy flow results using FNO, U-Net, CViT and MLP. The top row shows the reference solution and model predictions, and the bottom row shows the corresponding pointwise absolute errors on a logarithmic scale.}
    \label{fig:darcy_all_pred_error}
\end{figure}

IterCorr reduces the relative $L^2$ error for all four backbones in Table~\ref{tab: all results}. Figure~\ref{fig:darcy_all_pred_error} shows that the corresponding models recover the reference solution accurately under both training strategies, while IterCorr produces consistently smaller pointwise errors. 

\paragraph{KdV equation.} We evaluate the framework on the Korteweg-de Vries equation, a third-order nonlinear dispersive PDE defined on $(t, x) \in [0, 1]\times[-1, 1]$:
\begin{align*}
    &u_t + u u_x + \mu^2 u_{xxx} = 0 \\
    &u(0, x) = \cos(\pi x)
\end{align*}
with $\mu = 0.022$ and periodic conditions in space. The combination of nonlinear advection and a third-order dispersive term makes the physics-informed objective difficult to optimize over the full spatiotemporal domain.

We use a two-stage temporal curriculum for both the baseline and IterCorr models. The models are first trained on $t\in[0, 0.5]$ at a resolution of $126 \times 256$, after which the learned parameters and predicted field initialize training on $t \in [0, 1]$ at the target resolution of $251 \times 256$. To further facilitate convergence, causal weights are applied to the residual loss during both stages, as described in Appendix~\ref{app: causal weights}.

\begin{figure}
    \centering
    \includegraphics[width=1.0\linewidth]{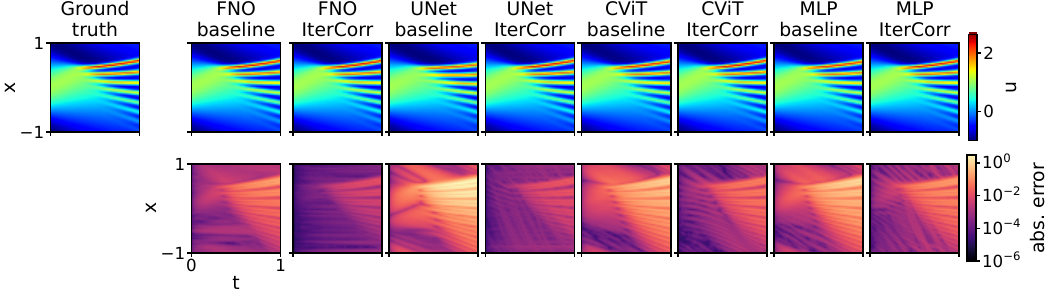}
    \caption{Qualitative results for the KdV equation using FNO, U-Net, CViT and MLP. The top row shows the reference spatiotemporal solution and model predictions, and the bottom row shows the corresponding pointwise absolute errors on a logarithmic scale.}
    \label{fig:kdv_prediction_error}
\end{figure}

Table~\ref{tab: all results} shows that IterCorr improves all four backbones on the KdV benchmark, although the magnitude of the gain varies across architectures. The largest improvement is obtained with U-Net, while FNO, CViT, and MLP also achieve lower errors than their equal-budget baselines. These results demonstrate that staged correction learning remains effective for a nonlinear dispersive equation involving a third-order spatial derivative. Figure~\ref{fig:kdv_prediction_error} further shows that the baseline predictions exhibit larger deviations along the evolving wave structures, whereas IterCorr more closely follows the reference trajectory and produces lower pointwise errors across most of the spatiotemporal domain. 

\paragraph{KS equation.} We finally consider the one-dimensional Kuramoto-Sivashinsky equation, which arises in several physical settings, including reaction-diffusion systems and flame-front propagation:
\begin{align}
    u_t + \alpha uu_x + \beta u_{xx} + \gamma u_{xxxx} = 0,
\end{align}
subject to periodic boundary conditions and an initial condition
\begin{align}
    u(0, x) = \cos(x)(1+\sin(x)).
\end{align}
We set
\begin{align}
    (\alpha, \beta, \gamma) = (\frac{100}{16}, \frac{100}{16^2}, \frac{100}{16^4})
\end{align}
and solve the equation on $(t, x) \in [0, 0.8] \times [0, 2\pi].$

Due to the chaotic dynamics of the KS equation, we adopt a time-marching strategy and partition the temporal domain into $16$ uniform windows. The solution is trained sequentially across these windows, with the terminal prediction from each window serving as the initial condition for the next. Within each window, both the baseline and IterCorr models are first trained on a coarse $51 \times 128$ grid and then refined on a $51\times 256$ grid. The coarse-grid parameters and predicted solution are used to initialize the fine-grid stage, yielding a reconstructed trajectory with an effective resolution of $801 \times 256$. To further improve the stability and accuracy of the sequential optimization, we incorporate the Scale-PINN loss \cite{chiu2026scale} into both methods; details are provided in Appendix~\ref{app:scalePinn}.

As shown in Table~\ref{tab: all results}, IterCorr reduces the final relative $L^2$ error by more than one order of magnitude for all four backbones. FNO, U-Net, and MLP all reach the $O(10^{-2})$ error regime, while CViT also improves substantially and reaches $O(10^{-1})$. These results show that the benefit of staged correction extends across substantially different neural architectures. For additional context, JaxPI \cite{wang2023expert} obtains a relative $L^2$ error of $1.15$ under the same problem setting, illustrating the difficulty of maintaining an accurate solution over the full temporal domain. 

\begin{figure}
    \centering
    \includegraphics[width=1.0\linewidth]{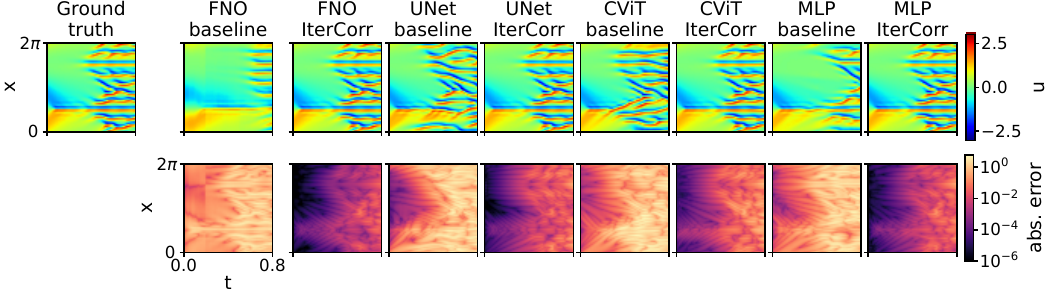}
    \caption{KS equation results using FNO, U-Net, CViT and MLP. The top row shows the reference trajectory and model predictions over the full temporal domain, and the bottom row shows the corresponding pointwise absolute errors on a logarithmic scale.}
    \label{fig:ks_prediction_error}
\end{figure}

\begin{figure}
    \centering
    \includegraphics[width=0.8\linewidth]{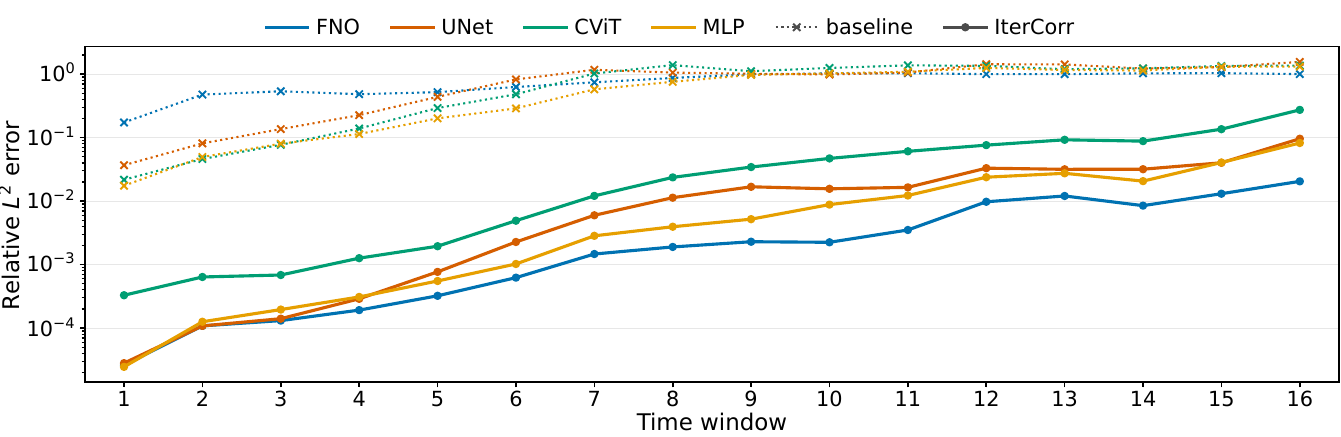}
    \caption{Relative $L^2$ errors over the $16$ temporal windows of the KS benchmark for the equal-budget baseline and IterCorr using FNO, U-Net, CViT and MLP. The vertical axis is shown on a logarithmic scale.}
    \label{fig:ks_window_error}
\end{figure}

Figure~\ref{fig:ks_window_error} provides a more detailed view of error accumulation across the $16$ temporal windows. The baseline errors grow rapidly and eventually approach values close to one for all four backbones, while IterCorr keeps the errors substantially lower over the full trajectory. FNO achieves the lowest errors through most of the later windows, with U-Net and MLP maintaining in a similar low-error range. CViT has higher errors but still stays well below its baseline. The qualitative results in Figure ~\ref{fig:ks_prediction_error} show the same pattern: IterCorr more accurately follows the reference trajectory and better preserves the fine-scale structures that emerge at later times.

To examine whether these architecture-dependent differences are primarily caused by the coarse-to-fine resolution curriculum, we additionally compare the two-stage coarse-to-fine training with training directly on the fine grid. As shown in Table \ref{tab:single_to_curriculum}, coarse-to-fine training improves all four backbones, with particularly large gains for CViT, U-Net, and MLP. The coarse stage provides an easier optimization problem that emphasizes the dominant large-scale structure, giving the fine-grid stage a better initialization before resolving smaller-scale features. The gain is more modest for FNO, which already performs well when trained directly on the fine grid, likely because its global spectral representation captures the dominant spatial structure effectively without relying as strongly on coarse-grid initialization. U-Net and CViT can benefit from the hierarchical transition in a different way: U-Net first learns broad structures with a larger effective physical receptive field on the coarse grid and then refines them locally, while CViT transfers the global representation learned from its patch-based attention to the finer resolution. For the coordinate-based MLP, the coarse grid reduces the difficulty of the initial optimization by suppressing fine-scale variations, enabling the model to first capture the dominant structure before refining the resolution on the fine grid.

\begin{table}[t]
\centering
\caption{Relative $L^2$ errors for the IterCorr with fine-grid-only and coarse-to-fine training on the KS equation across four neural backbones. Results are reported from a single random seed.}
\label{tab:single_to_curriculum}
\small
\setlength{\tabcolsep}{8pt}
\renewcommand{\arraystretch}{1.15}
\begin{tabular}{lcccc}
\toprule
Training Type & CViT & FNO & UNet & MLP \\
\midrule
fine grids            & $1.26$                & $1.89\times 10^{-2}$ & $7.95 \times 10^{-1}$ & $1.08$ \\
coarse-to-fine grids  & $1.12 \times 10^{-1}$ &$9.78\times 10^{-3}$ & $3.87\times 10^{-2} $& $3.26 \times 10^{-2}$ \\
\bottomrule
\end{tabular}
\end{table}

\paragraph{Stage-wise refinement behavior}
\begin{figure}
    \centering
    \includegraphics[width=0.8\linewidth]{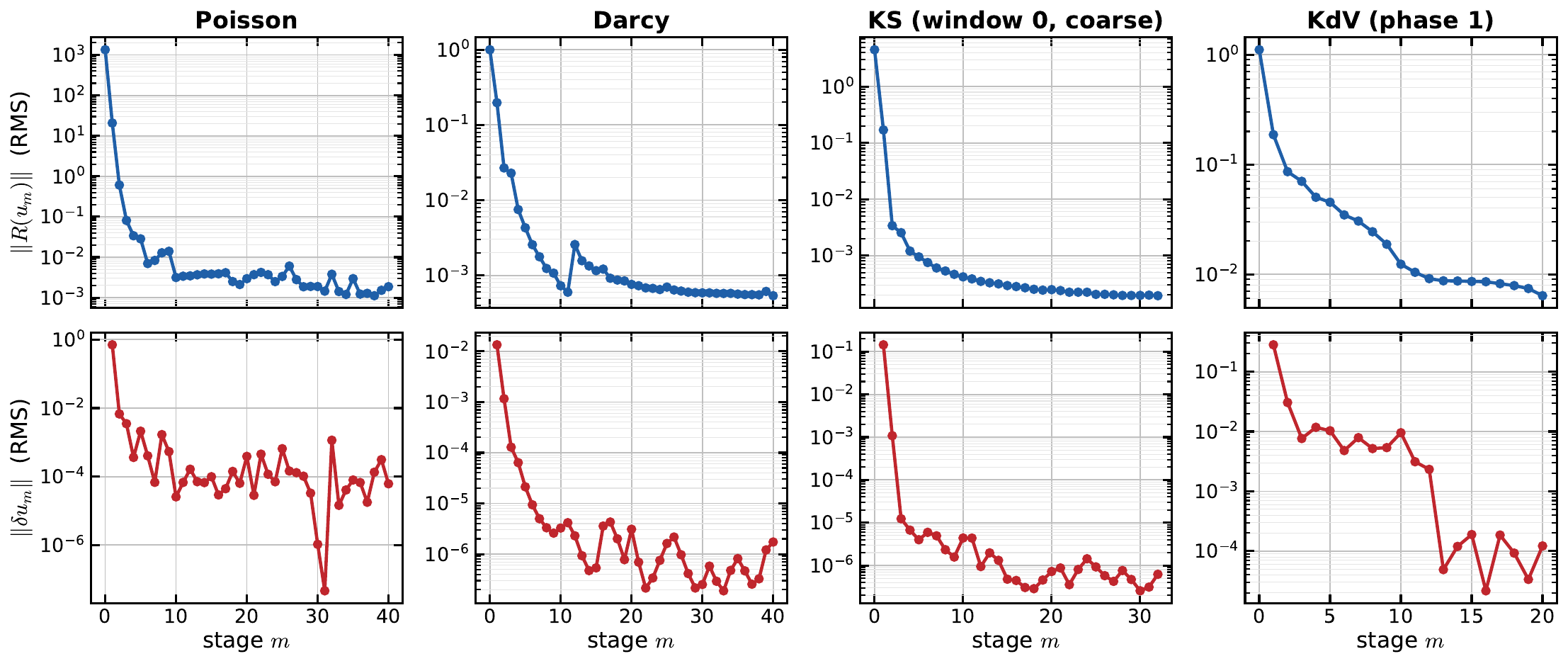}
    \caption{Stage-wise evolution of the residual norm $\|R(u_m)\|$and correction magnitude $\|\delta u_m\|$ for IterCorr with an FNO backbone. Results are shown for Poisson, Darcy flow, the first coarse-grid window of KS, and the first training phase of KdV. Both quantities decrease substantially over the refinement stages.}
    \label{fig:stage-wise refine}
\end{figure}
Figure~\ref{fig:stage-wise refine} shows how the residual and correction magnitude evolve over the outer refinement stages. For all four benchmarks, IterCorr rapidly reduces the residual during the early stages and continues to refine the solution in subsequent stages. At the same time, the correction magnitude decreases by several orders of magnitude. This behavior demonstrates the intended iterative refinement of IterCorr: successive correction stages drive the solution toward lower-residual states while reducing the magnitude of the remaining correction.

\subsection{Ablation study}
\paragraph{Ablation of noise annealing.}

We first isolate the contribution of noise annealing by comparing the IterCorr framework with a no-noise variant. The no-noise model retains the same staged correction procedure, backbone, optimizer, and total training budget, but removes the stochastic perturbations from the network input.

Table~\ref{tab:noise_ablation} reports the mean and standard deviation of the relative $L^2$ error over five random seeds for the Darcy flow and KS benchmarks. Noise annealing improves the average performance in all reported settings. The gains are generally larger on Darcy flow, particularly for MLP, FNO, and U-Net, while the improvements on KS are more moderate across four backbones.

These results indicate that annealed perturbations provide a useful but secondary contribution to the overall framework. Staged correction learning remains effective in the absence of noise, while noise annealing provides additional regularization that can improve the robustness and final accuracy of the learned updates. This interpretation is consistent with the sensitivity-regularization analysis in Section~\ref{sec: methodology}.

\begin{table}[!htp]
\centering
\caption{Ablation of noise annealing on the Darcy flow and KS benchmarks. We report the mean and standard deviation of the relative $L^2$ error over five random seeds. The no-noise variant retains the same staged correction procedure and training budget but removes the stochastic input perturbations. Lower values are better.}
\label{tab:noise_ablation}

\resizebox{\textwidth}{!}{%
\begin{tabular}{lcccc}
\toprule
\multirow{2}{*}{Backbone}
& \multicolumn{2}{c}{Darcy Flow}
& \multicolumn{2}{c}{KS} \\
\cmidrule(lr){2-3}
\cmidrule(lr){4-5}
& IterCorr w/o noise & IterCorr
& IterCorr w/o noise & IterCorr \\
\midrule

CViT
& $(3.90\pm1.63)\times10^{-5}$
& $\mathbf{(2.34\pm1.96)\times10^{-5}}$
& $(1.76 \pm 0.71)\times10^{-1}$
& $\mathbf{(1.02\pm0.69)\times10^{-1}}$ \\

FNO
& $(1.72\pm0.81)\times10^{-4}$
& $\mathbf{(8.70\pm3.91)\times10^{-5}}$
& $(2.79\pm0.35)\times10^{-2}$
& $\mathbf{(1.05\pm0.32)\times10^{-2}}$ \\

U-Net
& $(2.53\pm2.63)\times10^{-5}$
& $\mathbf{(1.33\pm0.83)\times10^{-5}}$
& $(4.54 \pm 1.81)\times10^{-2}$
& $\bm{(3.42\pm 1.28)\times10^{-2}}$ \\

MLP
& $(4.03\pm3.65)\times10^{-4}$
& $\mathbf{(1.17\pm0.26)\times10^{-4}}$
& $(4.32\pm 0.94)\times10^{-2}$
& $\mathbf{(3.19\pm0.96)\times10^{-2}}$ \\

\bottomrule
\end{tabular}%
}
\end{table}

\begin{figure}[!htp]
    \centering
    \includegraphics[width=0.6\linewidth]{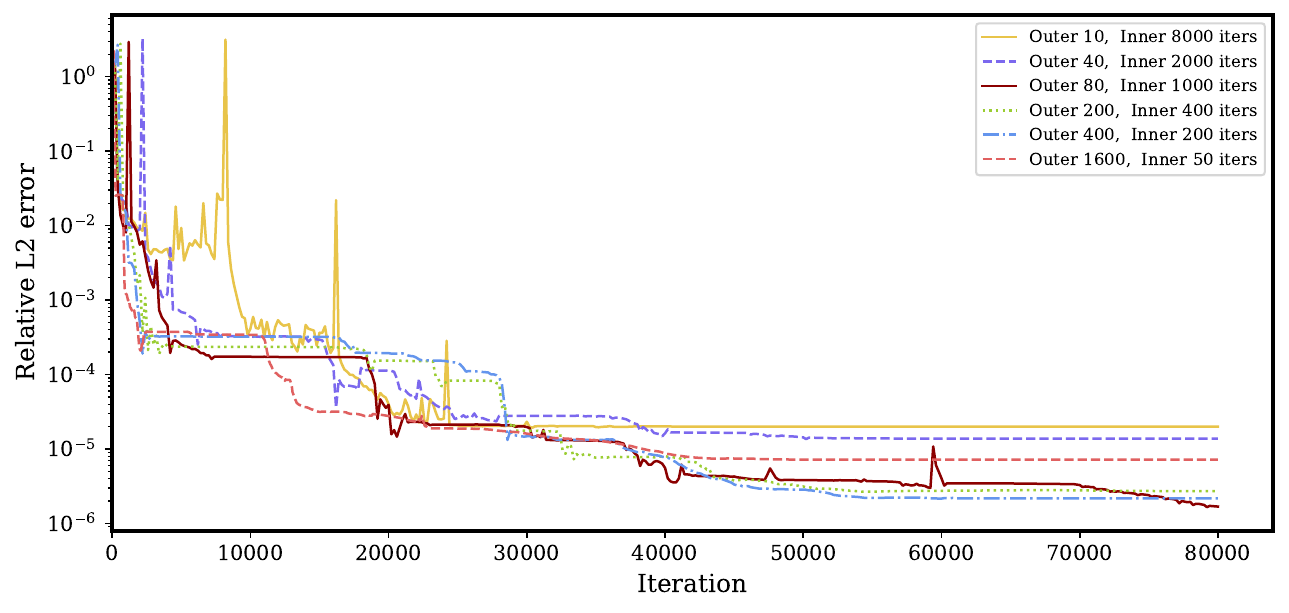}
    \caption{Relative $L^2$ error over training for different allocations of outer refinement stages $T$ and inner optimization steps $K$ on the Poisson benchmark. The total training budget is fixed at $T\times K = 80,000$.}
    \label{fig: ablation_loop}
\end{figure}

\paragraph{Sensitivity to the number of outer and inner steps.}
We next examine how allocating a fixed training budget between outer refinement stages and inner optimization steps affects performance. We keep the total number of gradient updates at $TK = 80000$ and consider
\begin{align}
    (T, K) \in \{(10, 8000), (40, 2000), (80, 1000), (200, 400), (400, 200), (1600, 50)\}.
\end{align}
Figure~\ref{fig: ablation_loop} reports the convergence of the relative $L^2$ error on the Poisson benchmark.

The results show that performance depends strongly on the balance between stage-wise refinement and optimization within each stage. With too few outer stages, such as $T = 10$, the model performs extensive optimization around only a small number of intermediate approximations, limiting the opportunities to update the accumulated solution. In contrast, when the number of outer stages is very large, each stage receives only a small number of optimization steps. For example, at $T = 1600$ and $K = 50$, the correction model may not be sufficiently optimized before the current approximation is updated.

Among the tested settings, $T=80$ and $K=1000$ achieve the lowest final error. These results suggest that effective training requires a moderate number of refinement stages together with sufficient optimization at each stage. Too few outer updates limit how often the accumulated solution is refined, whereas excessively short inner loops prevent the model from learning an effective correction at each stage.

\paragraph{Gaussian noise versus Gaussian random field}

We examine the effect of the noise covariance by comparing normalized i.i.d. Gaussian noise with spatially correlated Gaussian random field (GRF) noise using an FNO backbone. All other training settings are kept unchanged, and Table~\ref{tab:noise_type_ablation} reports the mean and standard deviation of the relative $L^2$ error over five random seeds.

The relative performance of the two noise types differs across the tested PDEs, but GRF noise performs at least as well as Gaussian noise in all three cases. On the Poisson equation, the two perturbations achieve near identical mean errors, while GRF produces lower variability across seeds. On Darcy flow and KS, GRF yields lower mean errors and smaller standard deviations. These results suggest that spatially correlated perturbations can provide a more effective noise model for the PDEs considered here. 

Importantly, both perturbation types yield effective IterCorr models across the tested problems, indicating that the method is not tied to a specific noise model.
The spatial and spectral structure of the injected noise can still affect optimization and final accuracy. The preferred noise covariance appears to be problem-dependent, potentially reflecting differences in the solution structure, the differential operator, and the sensitivity of the learned correction map. 

\begin{table}[t]
\centering
\caption{Comparison of normalized i.i.d. Gaussian and Gaussian random field (GRF) noise using an FNO backbone. We report the mean and standard deviation of the relative $L^2$ error over five random seeds. All other training settings are kept unchanged. Lower values are better.}
\label{tab:noise_type_ablation}
\small
\setlength{\tabcolsep}{8pt}
\renewcommand{\arraystretch}{1.15}
\begin{tabular}{lcc}
\toprule
PDE & GRF noise & Gaussian noise \\
\midrule
Poisson (FNO)     & $ (1.04\pm 0.59)\times 10^{-5}$ & $(1.04 \pm 0.66) \times 10^{-5}$ \\
Darcy Flow (FNO)  & $(8.70 \pm 3.91) \times 10^{-5}$ & $( 1.24\pm 0.85)\times 10^{-4}$ \\
KS (FNO)          & $(1.05 \pm 0.32) \times 10^{-2}$ & $(1.76\pm 0.63) \times 10^{-2}$ \\
\bottomrule
\end{tabular}
\end{table}

\paragraph{Correction prediction versus full-field prediction} 

We next examine whether the benefit of iterative refinement depends on predicting an additive correction relative to the current approximation. To this end, we compare the proposed correction-based model with a full-field variant that directly predicts the next solution estimate from the perturbed current iterate. The physical residual is evaluated on the predicted field, while the FNO backbone, noise schedule, outer and inner step allocation, optimizer, and total training budget are kept unchanged.

Table~\ref{tab: iteration type} shows that correction prediction yields substantially lower mean errors than full-field prediction on both Poisson and Darcy flow with the FNO backbone. Full-field prediction gives a modest reduction in mean error relative to the single-stage baseline on Poisson, while its mean error on Darcy flow remains close to the baseline value. These comparisons support additive correction prediction as an important design choice in the tested settings. They are consistent with the motivation for defining each update relative to the current approximation.

These results show that repeatedly applying a physics-supervised network is not sufficient on its own. By predicting an additive correction, each update is explicitly defined relative to the current approximation, so the network only needs to learn how to improve the current solution. Full-field prediction instead requires the network to reconstruct the complete solution at every refinement stage, which weakens the role of the current iterate and reduces the benefit of the staged refinement process. These results support additive correction prediction as a central design choice of IterCorr.

\begin{table}[t]
\centering
\caption{Comparison of correction prediction, full-field prediction, and the single-stage baseline using an FNO backbone. The two iterative variants differ only in the network output and the corresponding definition of the physics residual.}
\label{tab: iteration type}
\small
\setlength{\tabcolsep}{8pt}
\renewcommand{\arraystretch}{1.15}
\begin{tabular}{lccc}
\toprule
PDE & Correction prediction & Full-field prediction & Single-stage baseline  \\
\midrule
Poisson (FNO)     & $(1.04 \pm 0.59)\times 10^{-5}$ & $(6.53 \pm 1.53) \times 10^{-4}$ & $(8.83 \pm 4.25) \times 10^{-4}$\\
Darcy Flow (FNO)  & $(8.70 \pm 3.91)\times 10^{-5}$ & $(9.38 \pm 4.19)\times 10^{-4}$ & $(9.15 \pm 5.65) \times 10^{-4}$\\

\bottomrule
\end{tabular}
\end{table}

\paragraph{Automatic-differentiation residuals}
We further evaluate whether the proposed IterCorr framework extends to coordinate-based models whose physics residuals are computed using automatic differentiation. We consider the Poisson equation on $\Omega = [-1, 1]^2$:
\begin{align}
    \Delta u(x,y) = f(x,y),
\end{align}
with homogeneous Dirichlet boundary conditions and the manufactured solution
\begin{align}
    u_{gt}(x, y) = \sin(\pi x)\sin(\pi y) + 0.5 \sin(6\pi x)\sin(6\pi y)+ 0.3\sin(15\pi x )\sin(15\pi y),
\end{align}
where $f = \Delta u_{gt}$. The boundary condition is imposed exactly by multiplying the network output by
\begin{align}
    (1-x^2)(1-y^2).
\end{align}

Unlike the fixed-grid experiments above, the collocation points are dynamically resampled throughout training. At each optimization step, the domain is partitioned into uniformly sized cells, and one point is sampled uniformly from each cell. This changes the collocation coordinates between iterations while maintaining approximately uniform coverage of the domain.

At the outer stage $m$, a GRF realization is sampled on the cell grid and held fixed throughout the corresponding inner optimization. For a point $(x_i, y_i)$ sampled from cell $i$, the correction network takes
\begin{align}
    (x_i, y_i, v_m(x_i, y_i) + \sigma_m \epsilon_{m,i})
\end{align}
as input and predicts a pointwise correction to the accumulated solution $v_m$, where $\epsilon_{m,i}$ denotes the noise value assigned to the $i$-th cell. The noise values are passed as fixed inputs when computing the PDE residual. Consequently, automatic differentiation evaluates spatial derivatives through the accumulated solution and the correction networks, but not through the sampled noise values. 

After each outer stage, the optimized correction network is frozen and added to the accumulated solution. At subsequent stages, all previously learned correction networks are reevaluated at the newly sampled coordinates. Their parameters remain fixed, while their dependence on the spatial coordinates is retained when computing the derivatives required by the PDE residual. This allows the accumulated solution to remain differentiable with respect to $(x,y)$ even though it is represented by a sequence of frozen correction networks rather than by values stored on a fixed grid. The complete stage-wise procedure and implementation details are provided in Algorithm~\ref{alg:ad_self_diffusion} and Appendix~\ref{app: auto-diff experiments}.

\begin{table}[t]
\centering
\caption{Ablation of iterative refinement and noise conditioning under the automatic-differentiation formulation. Relative $L^2$ errors are reported as the mean and standard deviation over five random seeds. All methods use the same coordinate-based architectures, dynamically resampled collocation points, and automatic-differentiation residuals.}
\label{tab:sd_autodiff}
\small
\setlength{\tabcolsep}{8pt}
\renewcommand{\arraystretch}{1.15}
\begin{tabular}{lccc}
\toprule
PDE & baseline & IterCorr w/o noise & IterCorr \\
\midrule
Poisson      & $(2.96 \pm 3.33) \times 10^{-2}$ & $(7.76 \pm 7.40)\times 10^{-3} $ & $(4.15 \pm 2.15) \times 10^{-3}$\\

\bottomrule
\end{tabular}
\end{table}

Table~\ref{tab:sd_autodiff} compares the single-stage baseline, iterative correction without noise, and the complete IterCorr model over five random seeds. Both iterative variants achieve lower mean relative $L^2$ errors than the baseline, showing that staged correction learning remains effective when the residual is computed through automatic differentiation. The noise-free variant already provides a substantial improvement, while noise conditioning further reduces both the mean error and the variability across seeds. These results are consistent with the preceding ablations: iterative correction provides the primary improvement, while annealed perturbations offer an additional regularization benefit.

The automatic-differentiation formulation nevertheless incurs increasing computational cost as the number of outer stages grows. In the fixed-grid formulation, the updated solution can be stored directly after each stage. Here, evaluating the accumulated solution and its spatial derivatives requires reevaluating all previously learned correction networks at the current collocation points. Therefore, the evaluation cost and differentiation graph grow with the number of stages. Despite this additional cost, the experiment demonstrates that the proposed framework is not restricted to finite-difference or spectral residuals and can also be applied to coordinate-based models with dynamically resampled collocation points and automatic differentiation. 

We further compare the coordinate-based IterCorr variant with multi-stage neural networks (MSNNs) under the original MSNN benchmark setting in Appendix~\ref{app: msnn}.

\section{Discussion}

\paragraph{Limitations and future work.}

The experiments demonstrate the effectiveness of the proposed framework, while it still has several limitations. First, its computational and storage costs depend on how the solution is evaluated. For the fixed-grid problems considered in the main experiments, intermediate solutions can be stored directly on the prescribed grid, so earlier correction networks need not be retained, and the storage cost remains comparable to that of the baseline. However, evaluating the resulting solution on a different grid without interpolation requires retaining and sequentially applying all stage-wise correction networks. A similar stage-dependent cost arises in the automatic-differentiation formulation, where previous correction networks must be reevaluated at newly sampled coordinates. More compact representations of the accumulated solution may help reduce these costs.

Second, the current experiments mainly focus on instance-specific PDE solving on structured domains. Although the automatic-differentiation experiment extends the framework beyond fixed-grid residual evaluation, its performance on irregular geometries, unstructured meshes, and adaptive discretizations remains to be studied. The current formulation is also optimized separately for each prescribed PDE problem; whether correction models can be shared across parameterized families of coefficients, forcing terms, or initial conditions remains an open direction.

\paragraph{Conclusion.} 

We introduced IterCorr, a physics-informed framework for solving PDEs through iterative correction. The method updates the current solution estimate using state-dependent additive corrections learned from the governing residual. 
We also perturb the current solution estimate with decreasing noise levels to regularize correction learning.
Across a range of PDE benchmarks and neural backbones, IterCorr achieves lower relative $L^2$ errors than equal-budget single-stage physics-informed baselines.
The framework also extends to coordinate-based models with automatic-differentiation residuals. 
These results support iterative physics-informed correction as an effective alternative to single-stage full-field optimization for neural PDE solving.

\clearpage
\bibliographystyle{unsrt}
\bibliography{references}

%%%%%%%%%%%%%%%%%%%%%%%%%%%%%%%%%%%%%%%%%%%%%%%%%%%%%%%%%%%%
\clearpage
\appendix

\section{Analysis of Noise Annealing}
\subsection{Noise-Induced Sensitivity Regularization}
\label{app: noise_expansion}
We derive the small noise expansion used in Section~\ref{sec: methodology}. For a fixed refinement step, let
\begin{align}
    q_{\theta}(v;u) = \mathcal{R}(F_{\theta}(v;u)) \in \mathbb{R}^{d_r}
\end{align}
denote the residual of the refined field, where $v$ is the perturbed network input and $u$ is the clean current iterate. Consider
\begin{align}
    \mathcal{L}_{\sigma}(\theta; u) = \frac{1}{2}\mathbb{E}_{\epsilon}\left[\|q_{\theta}(u+\sigma \epsilon; u)\|_2^2 \right], \quad \epsilon \sim \mathcal{N}(0, \Sigma).
\end{align}
Assume that each component of $q_{\theta}$ is twice continuously differentiable with respect to its first argument $v$. To simplify notation, define
\begin{align}
    q = q_{\theta}(u; u), \quad J_q = \nabla_v q_{\theta}(v; u)|_{v =u},
\end{align}
and let
\begin{align}
    H_{q_i} = \nabla_v^2 q_{\theta,i}(v;u)|_{v = u}
\end{align}
be the Hessian of the $i$-th residual component. A component-wise Taylor expansion gives
\begin{align}
    q_{\theta,i}(u + \sigma \epsilon;u) = q_i + \sigma(J_q\epsilon)_i + \frac{\sigma^2}{2}\epsilon^TH_{q_i}\epsilon + o(\sigma^2).
\end{align}
In vector form
\begin{align}
    q_{\theta}(u+\sigma \epsilon; u) = q + \sigma J_q\epsilon + \frac{\sigma^2}{2}h(\epsilon) + o(\sigma^2),
\end{align}
where
\begin{align}
    h_i(\epsilon) = \epsilon^T H_{q_i}\epsilon.
\end{align}
Substituting this expansion into the squared residual yields
\begin{align}
\label{eq: taylor_expan}
    \frac{1}{2} \|q_{\theta}(u+\sigma\epsilon; u)\|_2^2 = \frac{1}{2}\|q\|_2^2 + \sigma q^TJ_q\epsilon + \frac{\sigma^2}{2}\|J_q\epsilon\|_2^2 + \frac{\sigma^2}{2}\sum_{i=1}^{d_r}q_i\epsilon^T H_{q_i}\epsilon + o(\sigma^2).
\end{align}
Taking expectations in Eq.~\eqref{eq: taylor_expan} and using $\mathbb{E}[\epsilon]=0$, $\mathbb{E}[\epsilon \epsilon^T] = \Sigma$, we obtain
\begin{align}
    \mathcal{L}_{\sigma}(\theta; u) = \frac{1}{2} \|q\|_2^2 + \frac{\sigma^2}{2}\|J_q\Sigma^{1/2}\|_F^2 + \frac{\sigma^2}{2} \sum_{i=1}^{d_r} q_i \Tr(H_{q_i}\Sigma) + o(\sigma^2).
\end{align}
The second-order correction contains two distinct terms. The Jacobian term $\frac{\sigma^2}{2}\|J_q\Sigma^{1/2}\|_F^2$ is nonnegative and directly penalizes sensitivity of the corrected residual to perturbations of the current iterate. The remaining term
\begin{align}
    \frac{\sigma^2}{2} \sum_{i=1}^{d_r} q_i \Tr(H_{q_i}\Sigma)
\end{align}
depends on both the current residual and the curvature of the residual map. If $q_{\theta}$ is locally affine in its input, then $H_{q_i} = 0$ and the curvature term vanishes exactly. Moreover, Cauchy-Schwarz inequality gives
\begin{align}
    \left| \sum_{i=1}^{d_r} q_i \Tr(H_{q_i}\Sigma)\right| \leq \| q\|_2\left(\sum_{i=1}^{d_r} \Tr(H_{q_i}\Sigma)^2\right)^{1/2},
\end{align}
Therefore, the curvature term vanishes as $\|q\|_2 \to 0 $, provided that the curvature traces remain bounded. Under these conditions,
\begin{align}
    \mathcal{L}_{\sigma}(\theta; u) \approx \frac{1}{2}\|q_{\theta}(u;u)\|_2^2 + \frac{\sigma^2}{2}\|J_q(u)\Sigma^{1/2}\|_F^2.
\end{align}

\subsection{Controlled Modal Experiment}
\label{app: modal experiment}

To delve deeper into how different noise schedules affect the learning of individual modes, we first construct a one-dimensional example:
\begin{align}
    u^{\ast}(x) = \sum_{k \in \mathcal{K}} A_k^{\ast}\sin(k\pi x),
\end{align}
where $\mathcal{K} = \{1,2,4,8,16,32\}$, and the target amplitudes are
\begin{align}
    A_1^{\ast} = A_8^{\ast} = 1, \quad A_2^{\ast} = A_{16}^{\ast} = 0.1, \quad A_4^{\ast} = A_{32}^{\ast} = 0.01.
\end{align}
The target therefore contains modes with different frequencies and amplitudes, allowing us to examine how these two properties affect the learning process.

Starting from $u_0 = 0$, we use IterCorr to approximate the target. At outer stage $m$, the corrector is trained with the supervised objective
\begin{align}
    \mathcal{L}_m(\theta) = \|u_m + D_{\theta}(\tilde{u}_m) - u^{\ast}\|_2^2, \quad m = 0, \dots, M-1,
\end{align}
where $\tilde{u}_m = u_m + \sigma_m \epsilon_m$. After the inner optimization at stage $m$, we measure the normalized error of each target mode:
\begin{align}
    r_k(m) = \frac{|A_{k,m} - A_k^{\ast}|^2}{|A_k^{\ast}|^2 + \epsilon_0}, \quad k \in \mathcal{K},
\end{align}
where $\epsilon_0 > 0$ is a small constant and
\begin{align}
    A_{k, m} = \frac{\langle u_m + D_{\theta}(\tilde{u}_m) , \sin(k \pi x) \rangle}{\langle \sin(k\pi x) , \sin(k \pi x) \rangle}.
\end{align}
We compare four noise schedules. For the annealed schedule, the noise scale decreases geometrically:
\begin{align}
    \sigma_m = \sigma_{\max} (\frac{\sigma_{\min}}{\sigma_{\max}})^{\frac{m}{M-1}}, \quad  m= 0, \dots, M-1,
\end{align}
where $M = 40$, $\sigma_{\max} = 0.5$ and $\sigma_{\min} = 10^{-4}$. The other three schedules are defined as follows:
\begin{itemize}
    \item No noise: $\sigma_m = 0$ for every stage.
    \item constant: $\sigma_m = \sqrt{\sigma_{\max} \sigma_{\min}}$ for every stage.
    \item Reverse: the values of the annealed schedule are applied in reverse order, so the noise scale increases during training. 
\end{itemize}
For all three noisy conditions, the perturbation is sampled in the sine-coefficient space:
\begin{align}
    \epsilon_m(x) = \sum_{k=1}^{64} \xi_{m,k}\sin(k\pi x), \quad \xi_{m,k} \sim \mathcal{N}(0,1).
\end{align}
We discretize the one-dimensional field using $256$ grid points and use an FNO with four Fourier layers, a latent width of $32$, and $64$ retained Fourier modes. Training consists of $40$ outer stages with $600$ AdamW steps per stage. All settings other than the noise schedule are kept fixed.

\begin{figure}
    \centering
    \includegraphics[width=1.0\linewidth]{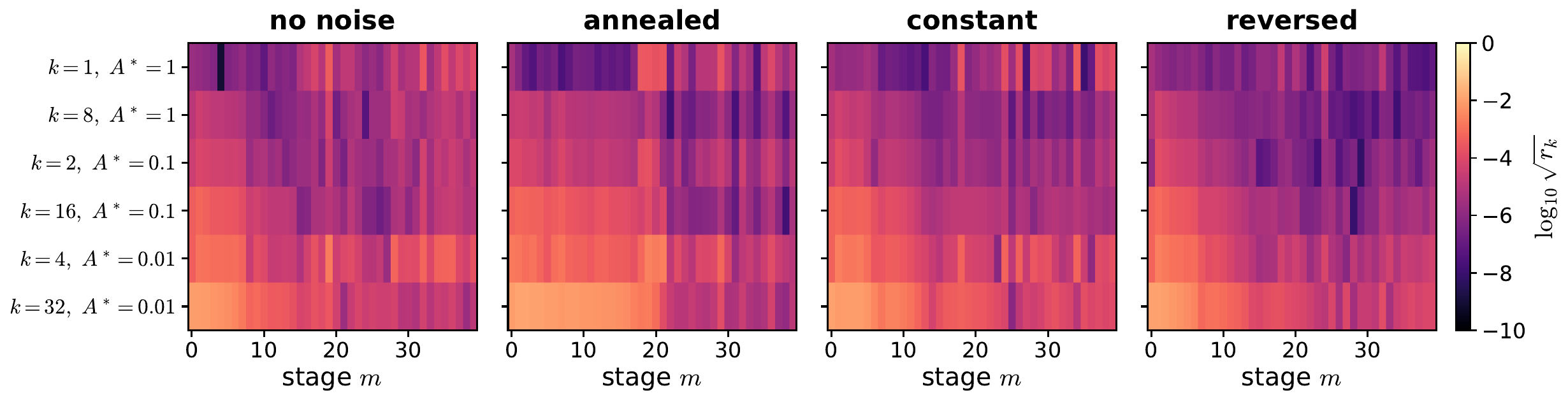}
    \caption{Evolution of the normalized errors under four noise schedules. Each row represents a Fourier mode with frequency $k$ and target amplitude $A^{\ast}$, and each column represents the refinement stage. The color shows $\log10 r_k(m)$, with darker color representing smaller errors. The modes are ordered by target amplitudes, with two frequencies included at each amplitude level.}
    \label{fig:modal_analysis_1d}
\end{figure}

Figure~\ref{fig:modal_analysis_1d} shows the evolution of normalized modal errors under four noise schedules. Modes with larger magnitudes generally reach low errors earlier, while modes with smaller magnitudes require more refinement steps. The two modes at each amplitude level also follow different error trajectories, showing that the learning process depends on frequency as well as amplitude. Under the annealed schedule, several less prominent modes show clear error reduction in the second half of training. In comparison, constant and reversed noise maintain stronger regularization in later stages, and their low-amplitude modes generally end with larger errors. Among the four schedules, annealing therefore provides the clearest transition from learning dominant modes to refining less prominent ones, supporting our choice of a decreasing noise schedule in IterCorr.

We next examine whether the same behavior appears in a two-dimensional example. The target function is
\begin{align}
    u^{\ast}(x, y) = \sin(4\pi x)\sin(2 \pi y) + \frac{1}{16} \sin(16 \pi x) \sin(64 \pi y).
\end{align}
Using the basis functions
\begin{align*}
    \phi_{k_1, k_2}(x, y) = \sin(2\pi k_1 x)\sin(2 \pi k_2 y),
\end{align*}
the target contains two modes: a dominant mode $(2, 1)$ with amplitude $1$, and a less prominent mode $(8, 32)$ with amplitude $1/16$. We apply the same four types of noise schedules with $120$ outer stages and record the normalized errors of both modes after each stage.

\begin{figure}
    \centering
    \includegraphics[width=1.0\linewidth]{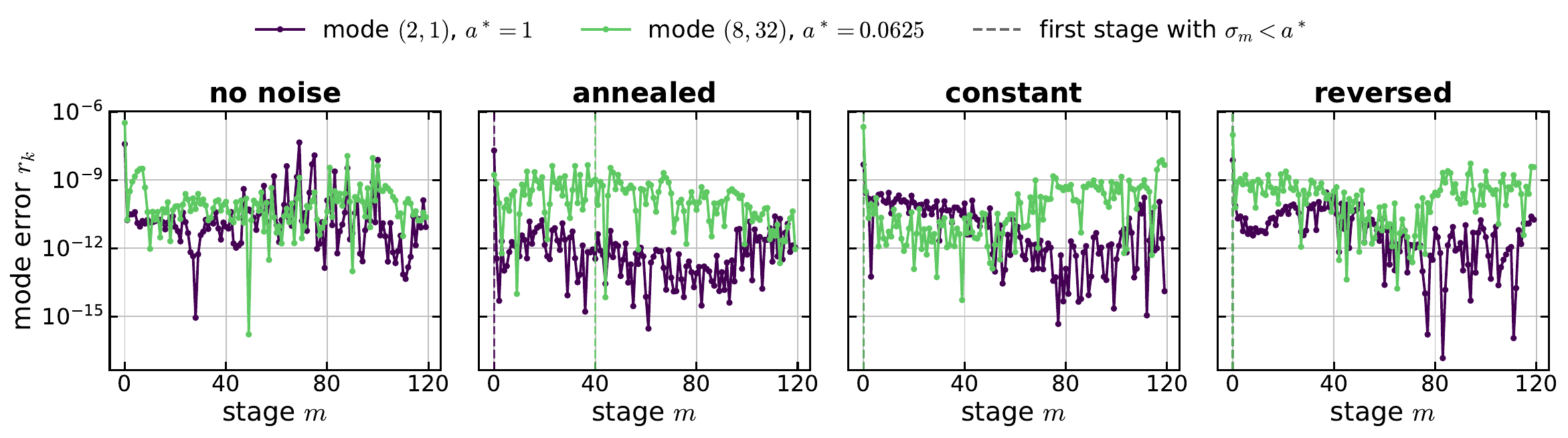}
    \caption{Evolution of the normalized mode errors for the two-dimensional target under four noise schedules. The purple curve represents the dominant mode $(2, 1)$ with amplitude $1$, and the green curve represents the less prominent mode $(8, 32)$ with amplitude $1/16$.}
    \label{fig:mode_error_2d}
\end{figure}

Figure~\ref{fig:mode_error_2d} shows a similar separation in their learning behavior. Under the annealed schedule, the dominant mode reaches a low error early in training, whereas the less prominent mode improves more gradually as the noise scale decreases. This result is consistent with the one-dimensional experiment.

\section{ Training protocol}
\label{app: training_protocol}
\subsection{Noise scale} The IterCorr training procedure consists of $T$ outer stages, with $K$ inner optimization steps per stage. At outer stage $m$, a perturbation $\epsilon_m$ with scale $\sigma_m$ is added to the current solution estimate
\begin{align}
    \tilde{u}_m = u_m + \sigma_m  \epsilon_m, \quad \epsilon_m \sim \mathcal{N}(0, \mathcal{C}_{GRF}), \quad \mathcal{C}_{GRF} = \eta^2(-\Delta + \tau^2I)^{-\alpha}.
\end{align}
Here, $\mathcal{C}_{GRF}$ defines the spatial correlation structure of the Gaussian random field. The perturbation $\epsilon_m$ is sampled using a spectral representation. Since the Laplacian is diagonalized by the Fourier basis, we write
\begin{align}
    \epsilon_m = \sum_k \lambda_k^{1/2}\xi_k\phi_k, 
\end{align}
where $\xi_k \sim \mathcal{N}(0, I)$, $\phi_k$ denotes the Fourier basis function with mode $k$, and $\lambda_k = \eta^2(4\pi^2|k|^2 + \tau^2)^{-\alpha}$ is the covariance eigenvalue of $\mathcal{C}_{GRF}$. In practice, we sample the Fourier coefficients, scale them by $\lambda_k^{1/2}$, and transform them back to physical space using an inverse FFT. In our experiments, we set $(\alpha, \tau) = (2.0, 7.0)$, $\eta = \tau ^{(2\alpha - d)/2}$, where 
$d$ is the number of spatial dimensions of $\epsilon_m$.

Alongside the GRF-based spatial structure of $\epsilon_m$, the noise scale $\sigma_m$ controls the perturbation magnitude at each outer iteration $m$, and is defined as $\sigma_m = \sqrt{1 - \bar{\alpha}_m}$, where $\bar{\alpha}_m = \prod_{i=0}^m(1 - \beta_i)$ is the cumulative product of $(1 - \beta_i)$, and $\beta_m$ follows the linear schedule proposed by \cite{ho2020denoising}:

\[
\beta_m = \beta_{\min} + \frac{m}{T-1}(\beta_{max} - \beta_{\min}), \quad m = 0,\cdots, T-1,
\]
with $\beta_{\min} = 0$, $\beta_{\max} = 1e-4$, and the resulting noise levels are arranged in decreasing order, such that $\sigma_0$ corresponds to the highest noise level and $\sigma_{T-1}$ to the lowest. 

The noise schedule used in the PDE benchmarks differs from that in the controlled modal experiment in Appendix~\ref{app: modal experiment}. The controlled experiment uses a wider geometric range to make the stagewise changes in modal learning more visible. In the PDE benchmarks, stronger perturbations impaired early-stage optimization, so we use the smaller diffusion-based schedule defined above. We also adjust the perturbation according to the characteristic magnitude of the solution. The Darcy solution has a magnitude of approximately $10^{-2}$, and we therefore multiply its perturbation by $0.01$. No additional scaling is applied to Poisson, KdV, or KS, whose solution magnitudes are of order one. This scaling makes the perturbation-to-solution ratio comparable across the four benchmarks.

\subsection{Optimizer Setting} 
We use AdamW with weight decay of ($10^{-5}$) for the neural network experiments. The learning rates and their schedules vary across backbones and experimental settings. Detailed optimizer configurations and training scripts are provided in ~\href{https://github.com/VivianWu2021/IterCorr}{GitHub repository}. 

\subsection{Computational Resources and Wall-clock Time}

\label{sec:wall_clocl}

All experiments were implemented in JAX/Flax. The timing experiments were conducted on a single NVIDIA RTX 6000 Ada Generation GPU (48\,GB). We compare the wall-clock training times of IterCorr and the single-stage baseline on the Poisson and Darcy benchmarks with four neural backbones. Both methods use the same budget of 80,000 gradient updates. The reported time covers the full training call, including JIT compilation and periodic evaluation (every 200 updates), with experiment logging disabled.

\begin{table}[ht]
\centering
\caption{Wall-clock training times (in seconds) of the
single-stage baseline and IterCorr, both with 80{,}000
gradient updates. Ratio = IterCorr time / baseline time.}
\label{tab:wall_clock}
\small
\setlength{\tabcolsep}{6pt}
\begin{tabular}{lrrrrrr}
\toprule
& \multicolumn{3}{c}{Poisson}
& \multicolumn{3}{c}{Darcy} \\
\cmidrule(lr){2-4}\cmidrule(lr){5-7}
Backbone & Baseline(s) & IterCorr(s) & Ratio
         & Baseline(s) & IterCorr(s) & Ratio \\
\midrule
FNO   & 512.0 & 514.8 & 1.01 & 149.9 & 150.6 & 1.00 \\
U-Net & 497.4 & 490.4 & 0.99 & 561.1 & 565.0 & 1.01 \\
CViT  & 946.4 & 934.2 & 0.99 & 926.1 & 932.1 & 1.01 \\
MLP   & 71.0 & 81.3 & 1.15 & 73.1 & 73.2 & 1.00 \\
\bottomrule
\end{tabular}
\end{table}

As shown in Table~\ref{tab:wall_clock}, IterCorr and the baseline have comparable training times: in seven of the eight configurations, the difference is below 1.5\%, with neither method consistently faster. The apparent 15\% gap for the Poisson MLP is largely attributable to run-to-run timing variability; when measured within the same process, IterCorr incurs only about 2\% additional cost per update. This is consistent with the fixed-grid implementation, where the additional operations of IterCorr, including noise sampling and solution updates, are amortized over thousands of gradient updates.

\subsection{ScalePINN} 
\label{app:scalePinn}
Both the IterCorr model and the baseline model include a PDE residual loss
\[
\mathcal{L}_{PDE} = \|\mathcal{F}(u(x;w))\|_2^2
\]
At optimization step $k$, Scale-PINN \cite{chiu2026scale} augments this term by introducing a sequential correction:
\[
\mathcal{L}_{PDE}^{(k)} = \left\|\mathcal{F}(u(x; w_k)) + \left(\frac{1}{\tau_{sc}}(1 - \alpha^2\nabla^2)(u(x; w_k) - u(x; w_{k-1}))\right)\right\|_2^2
\]
Here $\mathbb{P}_{\alpha} = 1 - \alpha^2 \nabla^2$ is the Helmholtz operator. The correction term depends on the difference between the current and previous network predictions, and can be interpreted as a smoothed residual correction inspired by implicit residual smoothing in numerical analysis. This design improves optimization stability and convergence with little additional computational cost. We employ this Scale-PINN loss in solving the KS equation. 

\subsection{Causal Weight Learning}
\label{app: causal weights}
When training neural networks to solve time-dependent PDEs, a well-known failure mode is that the network tends to minimize residual loss at later time steps rather than accurately resolving the initial condition, thereby violating the temporal causal structure of the problem. To address this, we adopt the training strategy proposed by Wang et al. \cite{wang2022respecting}, which introduces a set of causal weights to reweight the PDE residual loss, prioritizing residuals at earlier times during training. 

Specifically, the temporal domain is divided into $M$ non-overlapping subdomains of equal size. All collocation points within the same subdomain share the same causal weight, which is computed as:
\[
w_m = \exp(-tol \cdot \sum_{i=1}^{m-1} r_i), \quad m = 1,\cdots, M,
\]
where $r_i$ is the mean squared residual over subdomain $i$, and tol is a hyperparameter controlling the steepness of the weighting. The causal residual loss is then
\[
\mathcal{L}_{res} = \frac{1}{M}\sum_{m=1}^M w_m \cdot r_m.
\]
Intuitively, $w_m$ is small when the residuals at earlier subdomains are large, effectively preventing the network from fitting later time steps before the solution at earlier time steps is adequately resolved. As training progresses and earlier residuals decrease, the weights propagate forward, gradually activating later subdomains. In our setting, we divide the time domain into $M = 5$ equal subdomains and set $tol = 2.0$. This causal weighting scheme is applied consistently to both IterCorr and the baseline.

\section{Neural Network Architectures} 
\label{app: neural_architecture}
We evaluate four neural network backbones -- FNO, U-Net, CViT, and MLP -- across four PDE benchmarks (Poisson, Darcy, KdV, and KS). All models are implemented in JAX/Flax. Below, we describe each architecture.

\subsection{Fourier Neural Operator (FNO)} 
We follow the original architecture \cite{li2020fourier}. The network takes a tensor of shape $(B,H,W,3)$ as input, where the three channels correspond to the solution field and two spatial coordinate grids. The architecture consists of three stages: (i) a pointwise lifting layer (Dense: $3 \to d$) that maps the input to a latent representation of width $d$; (ii) four successive Fourier integral operator layers, each comprising a spectral convolution in the truncated Fourier domain (retaining ($m_1 = m_2 = 40$) modes per spatial dimension) summed with a pointwise linear residual branch, followed by a GELU activation; and (iii) a two-layer projection head (Dense: $d \to 128 \to 1$, with GELU) that maps the latent representation to a scalar output field. The latent width is $d = 64$ for Poisson and KdV, and $d = 32$ for Darcy and KS.

\subsection{U-Net} 
We use a U-Net \cite{ronneberger2015u} with Fourier-augmented residual blocks. The input is a tensor of shape $(B, H, W, 3)$ comprising the solution field and two coordinate grids. An initial $3 \times 3$ convolution projects the input to a base channel width of $32$. The encoder applies residual blocks at multiple resolution levels with channel multipliers $(1,2,2,4)$ for Poisson, Darcy, and KdV, and $(1, 2, 4)$ for KS. The two finest levels use Fourier residual blocks that combine a spectral convolution with a pointwise $1\times 1$ convolution, while coarser levels use standard residual blocks. The Fourier modes are $(m1, m2) = (32, 32)$ for Poisson and Darcy, $(16, 48)$ for $KS$, and $(40, 64)$ for KdV. Each resolution level contains $n_{\text{blocks}} = 2$ residual blocks. The bottleneck applies two standard residual blocks. The decoder mirrors the encoder, using standard residual blocks with skip connections and upsampling via transposed convolution. A final $3\times 3$ convolution projects to the scalar output. 

\subsection{Continuous Vision Transformer (CViT)}
We use CViT \cite{dosovitskiy2020image, wang2024cvit} as a third backbone. The input is the solution of shape $(B, H, W, 1)$, without appended coordinate grids. The architecture consists of three components: (i) a patch embedding module that tokenizes the input via a strided convolution (patch size $8\times 8$ for Poisson, Darcy and KdV; $4\times 8$ for KS); (ii) an encoder that adds $2D$ sinusoidal positional embeddings to the patch tokens, followed by $6$ self-attention blocks (embedding dimension 192, 12 attention heads); and (iii) a decoder that embeds query coordinates via Fourier positional embeddings, applies a cross-attention block (embedding dimension 512, 8 heads) to attend over encoder outputs, and produces the prediction at each query point through a subsequent MLP (ratio 3, depth 2).

\subsection{Fourier-feature MLP} In addition to the field-based backbones, we use a pointwise MLP equipped with a Fourier-feature coordinate embedding, motivated by its ability to improve the representation of high-frequency functions in low-dimensional domains \cite{tancik2020fourier}. At each spatial or spatiotemporal location $\bm{x}$, the network receives the coordinate and the local value $v(\bm{x})$ of the input field:
\begin{align}
    (\bm{x}, v(\bm{x})).
\end{align}
The coordinate is mapped to 
\begin{align}
    \gamma(\bm{x}) = [\cos(\bm{x}B), \sin(\bm{x}B)],
\end{align}
where $B$ is initialized from a zero-mean Gaussian distribution and optimized jointly with the remaining model parameters. The Fourier representation has dimension $256$ and is concatenated with the local field value before being passed to four fully connected hidden layers of width $256$ with tanh activations. A final linear layer produces a scalar output at each location. The same pointwise network is evaluated independently at each discretization point, and the outputs are assembled into a field with the same discretization as the input. 

The initialization scale of the Fourier embedding is selected separately for each benchmark. We use an embedding scale of $30.0$ for Poisson, $5.0$ for Darcy flow and KS, and $15.0$ for KdV. All other architectural settings are kept unchanged across the four main PDE experiments. 

\section{Benchmark Setting}
\label{app: eqn_setting}
\subsection{2D Poisson's equation}
The solution field is represented on a uniform $128\times 128$ grid. We use $T =40$ outer stages, with $K=2000$ optimization steps at each stage. The initial approximation is
\[
u_0(x, y) = \sin(2\pi x)\sin(2\pi y),
\]
which is a low-frequency periodic field.

\subsection{Darcy's Flow}

\begin{figure}
    \centering
    \includegraphics[width=0.7\linewidth]{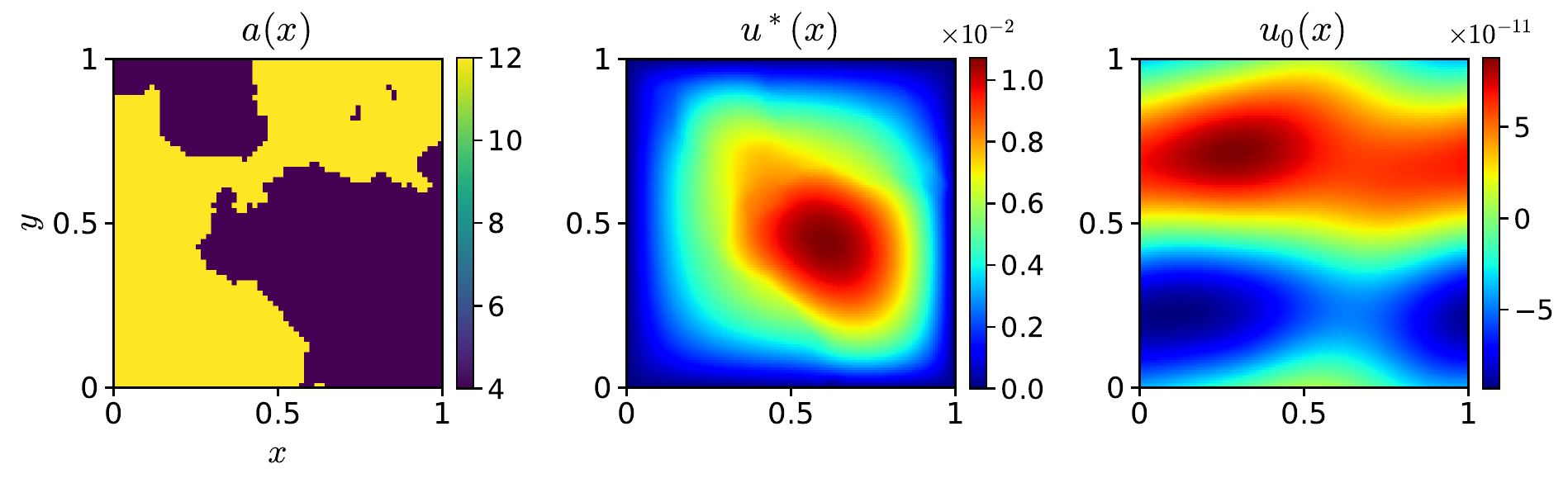}
    \caption{Darcy flow: Left: coefficient field $a(x)$; Mid: ground truth; Right: initial solution $u_0$ sampled from GRF.}
    \label{fig: darcy_a_u}
\end{figure}

The coefficient field $a(x)$ follows a piecewise constant distribution 
\begin{align}
    \mu = \psi_{\#}\mathcal{N}(0, (-\Delta + 9I)^{-2})
\end{align}
 where 
 \[
 \psi(z) = 
 \begin{cases}
     12, & z\geq 0,\\
     3, & z < 0.
 \end{cases}
 \]
 We use one coefficient realization from the dataset of \cite{li2024physics} and represent the solution on a $128 \times 128$ grid. The initial approximation $u_0$ is sampled from GRF with setting $(\alpha, \beta, \gamma) = (10, 10, 1)$. To reduce the magnitude imbalance in the governing equation, the raw network output $\tilde{u}_{\theta}$ is rescaled as
 \begin{align}
     u_{\theta} = \frac{\tilde{u}_{\theta}}{50 N^{0.3}},
 \end{align}
 where $N = 128$ is the number of grid points along each spatial dimension. We use $T = 40$ outer stages and $K = 2000$ optimization steps per stage. The coefficient field, reference solution, and initial approximation are shown in Figure~\ref{fig: darcy_a_u}.

\subsection{Kuramoto-Sivashinsky (KS) equation}
The reference trajectory is generated using the ETDRK4 solver \cite{kassam2005fourth, cox2002exponential} at a resolution of $401 \times 1024$ within each temporal window. It is downsampled to coarse $ 51 \times 128$ and fine $51 \times 256$ grids for evaluation. The transition from the coarse grid to the fine grid is performed through spectral upsampling with Fourier zero-padding. At each resolution, IterCorr uses $T = 32$ outer stages with $K = 2000$ optimization steps per stage. The initial-condition loss is assigned a weight of $\lambda_{ic} = 10^4$, and the correction regularization weight is set to $\lambda_u = 10^{-2}$.

\subsection{Korteweg-de Vries (KdV) equation}
The reference solution is generated using an ETDRK4 solver at a resolution of $1001 \times 1024$ and downsampled to $251\times 256$ for evaluation. In the first phase, defined on $t\in [0, 0.5]$, the initial approximation $u_0$ is constructed by repeating the initial condition $u(0, x) = \cos(\pi x)$ along the temporal dimension:
\begin{align}
    u_0(t, x) = u(0, x), \quad t\in [0, 0.5].
\end{align}
In the second phase, the temporal domain is extended to $t \in [0, 1]$. The initial approximation is formed by concatenating the phase-one prediction with its terminal time slice repeated over $t\in(0.5, 1.0]$. Thus, the second half of this initial field is a constant extrapolation of the terminal phase-one prediction.
To obtain a sufficiently accurate correction before the first update of the phase-two initial approximation, the first outer stage of phase two uses $20,000$ inner optimization steps, while all subsequent stages use $K = 2000$ steps. IterCorr uses $T = 20$ outer stages in phase one and $T = 80$ outer stages in phase two. The initial-condition loss weight is set to $\lambda_{ic} = 10^4$, and the correction regularization weight is $\lambda_u = 10^{-7}$.

\section{Additional Settings}

\subsection{Automatic-differentiation formulation.}
\label{app: auto-diff experiments}

In the automatic-differentiation formulation, the accumulated solution cannot be stored only as values on a fixed grid, because its dependence on the spatial coordinates must be preserved when evaluating the PDE derivatives. Unlike the main implementation summarized in Algorithm~\ref{alg: self-diffusion}, each outer stage introduces a newly initialized network. Once trained, the network is frozen and reevaluated at the collocation points sampled in all subsequent stages. The resulting stage-wise procedure is summarized in Algorithm~\ref{alg:ad_self_diffusion}.

\begin{algorithm}[t]
\caption{Coordinate-based IterCorr variant with automatic-differentiation residuals}
\label{alg:ad_self_diffusion}
\begin{algorithmic}[1]
\Require Number of stages $T$, inner steps $K$, embedding scales
$\{\gamma_m\}_{m=0}^{T-1}$, correction scales
$\{c_m\}_{m=0}^{T-1}$, noise scales
$\{\sigma_m\}_{m=0}^{T-1}$, and boundary mask $b(\mathbf{x})$
\State Initialize the unconstrained field $v_0(\mathbf{x}) \equiv 0$
\State Initialize an empty collection of frozen stage networks
\For{$m=0,\ldots,T-1$}
    \State Sample a stage-wise perturbation field $\epsilon_m$
    \State Initialize a Fourier-feature MLP
    $D_{\theta_m}^{(\gamma_m)}$ with embedding scale $\gamma_m$
    \State Initialize its final linear layer to zero
    \For{$k=1,\ldots,K$}
        \State Sample one collocation point from each spatial cell
        \ForAll{sampled points $\mathbf{x}$}
            \State $v \gets 0$
            \For{$j=0,\ldots,m-1$}
                \State
                $v \gets v
                + c_j D_{\theta_j}^{(\gamma_j)}
                \bigl(\mathbf{x},v+\sigma_j\epsilon_j(\mathbf{x})\bigr)$
            \EndFor
            \State
            $v_{\theta_m} \gets v
            + c_m D_{\theta_m}^{(\gamma_m)}
            \bigl(\mathbf{x},v+\sigma_m\epsilon_m(\mathbf{x})\bigr)$
            \State
            $u_{\theta_m}(\mathbf{x})
            \gets b(\mathbf{x})v_{\theta_m}$
        \EndFor
        \State Update $\theta_m$ by minimizing
        \[
        \frac{1}{|\mathcal{X}_k|}
        \sum_{\mathbf{x}\in\mathcal{X}_k}
        \left|
        \mathcal{R}[u_{\theta_m}](\mathbf{x})
        \right|^2,
        \]
        where the spatial derivatives are computed by automatic differentiation
    \EndFor
    \State Freeze and store $\theta_m$
\EndFor
\State \Return the accumulated field $u_T$
\end{algorithmic}
\end{algorithm}

The domain is partitioned into $64\times 64$ uniform cells, and one collocation point is sampled independently from each cell at every optimization step. Model accuracy is evaluated on a uniform $256 \times 256$ grid. We use $T = 6$ outer stages and $K=10,000$ optimization steps per stage, giving a total training budget of $60,000$ gradient updates.

Each correction model is a Fourier-feature MLP with a $256$-dimensional coordinate embedding, four hidden layers of width $128$, and tanh activations. The embedding scales are increased across stages according to
\begin{align}
    (\gamma_0, \cdots, \gamma_5) = (5, 5, 10, 10, 15, 15),
\end{align}
while the corresponding correction-output multipliers are
\begin{align}
    (c_0, \dots, c_5) = (1, 1, 0.1, 0.1, 0.1, 0.1).
\end{align}
The final linear layer of every newly introduced network is initialized to zero, so the accumulated solution remains unchanged at the beginning of each outer stage.

For the IterCorr variant, a GRF realization is sampled independently at each outer stage and held fixed throughout its inner optimization. We use the covariance parameters $(\alpha, \tau) = (3, 7)$, with the amplitude normalization defined in Appendix~\ref{app: training_protocol}. The first stage is unperturbed ($\sigma_0 = 0$), while the remaining five stages use the nonzero noise levels arranged in decreasing order, with $\beta_{min} = 10^{-4}$ and $\beta_{\max} = 10^{-2}$. The IterCorr variant without noise uses the same six-stage configuration but sets $\sigma_m = 0$ at every stage. The single-stage baseline uses one network with $\gamma_0 = 5$ and $c_0 = 1$, trained for the full $60,000$ updates.

All models are trained using AdamW with an initial learning rate of $10^{-3}$, an exponential decay factor of $0.95$ every $1000$ steps, weight decay $10^{-5}$, and gradient clipping with a maximum norm of $1.0$. Results are reported over five random seeds.

\subsection{Comparison with Multi-Stage Neural Networks.}
\label{app: msnn}
Following the multi-stage neural network (MSNN) framework of Wang and Lai \cite{wang2024multi}, we consider the first-order ordinary differential equation:
\begin{align}
    \frac{du}{dx} = u + x, \quad u(0) = 0, \quad x\in [-1, 1],
\end{align}
whose exact solution is
\begin{align}
    u_{gt}(x) = e^x - x - 1.
\end{align}
Starting from $u_0(x) = 0$, stage $m$ of MSNN trains a newly initialized network $N_{\theta_m}$ and forms the candidate approximation
\begin{align}
    \hat{u}_{m+1}(x; \theta_m) = u_m(x) + c_m N_{\theta_m}(x),
\end{align}
where $c_m$ is a stage-dependent correction multiplier. After optimization, the network is frozen, and the accumulated approximation is updated as
\begin{align}
    u_{m+1}(x) = \hat{u}_{m+1}(x; \theta_m^{\ast}).
\end{align}
Each correction model is a three-hidden-layer MLP of width $20$. Its first hidden representation is
\begin{align}
    h^{(1)}_m(x) = \phi_m(s_mW_m x + \beta_m),
\end{align}
where $s_m$ is the first-layer frequency scale. We use
\begin{align}
    (\phi_0, \phi_1, \phi_2) = (\tanh, \sin, \sin), 
\end{align}
while the remaining hidden layers use $\tanh$ activations. The first stage uses $s_0 = 1$. At each subsequent stage,
\begin{align}
    s_m = 3Z_m + 1, \quad m \geq 1,
\end{align}
where $Z_m$ is the number of sign changes in the residual of the current approximation $u_m$, evaluated on a uniform grid. This adaptive scaling increases the representational frequency of the later correction networks according to the residual oscillation.

To construct the IterCorr variants under the same MSNN training setup, we replace the coordinate-only correction by
\begin{align}
    \hat{u}_{m+1}(x; \theta_m) = u_m(x) + c_mN_{\theta_m}(x, q_m(x)),
\end{align}
where 
\begin{align}
    q_m(x) = u_m(x)
\end{align}
for IterCorr without noise and 
\begin{align}
    q_m(x) = u_m(x) + \sigma_m \xi_m(x)
\end{align}
for IterCorr, with $\xi_m$ denoting a Gaussian random field sampled once and held fixed throughout stage $m$. Only the coordinate $x$ is passed through the frequency-scaled first layer; the state variable is concatenated afterward:
\begin{align*}
    \tilde{h}^{(1)}_m(x) = [h_m^{(1)}(x), q_m(x)].
\end{align*}
Thus, the adaptive frequency scale acts on the coordinate input without rescaling the state channel.

For this benchmark equation, define the residual 
\begin{align}
    r[v](x) = \partial_x v(x) - v(x) - x.
\end{align}
The stage-$m$ network is trained using
\begin{align}
    \mathcal{L}_m(\theta_m) = \frac{\hat{u}_{m+1}(0; \theta_m)^2 + \omega_m^{eq}(\mathbb{E}_x[r[\hat{u}_{m+1}]^2] + \omega_m^{dx}\mathbb{E}_x[(\partial_x r[\hat{u}_{m+1}])^2])}{\mathcal{L}_{m, \text{init}}},
\end{align}
where $\mathcal{L}_{m, \text{init}}$ denotes the value of the numerator at the initialization of the stage-$m$ network. The residual-gradient term emphasizes rapidly varying errors, while the stage-wise normalization maintains a usable optimization scale for the small corrections learned at later stages. Each stage is first optimized with Adam. The first two stages are subsequently refined with L-BFGS, whereas the final stage uses Adam only.

The original MSNN uses
\begin{align}
    (c_0, c_1, c_2) = (1, 10^{-7}, 10^{-12}),
\end{align}
whereas the two state-conditioned variants use
\begin{align}
    (c_0, c_1, c_2) = (1, 10^{-7}, 10^{-13}).
\end{align}
These multipliers map the raw network outputs to the substantially smaller corrections required at later stages. Because these corrections are both increasingly oscillatory and small in amplitude, their numerical scale is important for successful optimization. Apart from state conditioning, noise injection, and the final-stage correction multiplier, the three methods use the same frequency-scale rule, loss weights, collocation strategy, and optimization schedule. 

\begin{table}[t]
\centering
\caption{Comparison with the multi-stage neural network (MSNN) of Wang and Lai \cite{wang2024multi}. Relative $L^2$ errors are reported as the median and full range over five random seeds. All three methods reach the near-machine-precision regime.}
\label{tab: msnn_comparison}
\small
\setlength{\tabcolsep}{8pt}
\renewcommand{\arraystretch}{1.15}
\begin{tabular}{lccc}
\toprule
Training mode & Median & Range \\
\midrule
MSNN   & $1.328  \times 10^{-13}$ & $2.059 \times 10^{-14}$ to $4.184\times 10^{-12}$ \\
IterCorr w/o noise  &  $2.040 \times 10^{-13}$ & $1.429 \times 10^{-14}$ to $2.424\times 10^{-12}$\\
IterCorr &$3.004 \times 10^{-14}$ &  $1.650 \times 10^{-14}$ to $2.544\times 10^{-12}$\\

\bottomrule
\end{tabular}
\end{table}

As shown in Table~\ref{tab: msnn_comparison}, all three methods reach the near-machine-precision regime. The IterCorr variant achieves the lowest median relative $L^2$ error, but the error ranges overlap substantially across the three methods. The comparison therefore does not establish a robust accuracy advantage over the original MSNN. Instead, it shows that state-conditioned correction and noise perturbation can be incorporated into the MSNN training framework while preserving its near-machine-precision convergence.

%%%%%%%%%%%%%%%%%%%%%%%%%%%%%%%%%%%%%%%%%%%%%%%%%%%%%%%%%%%%

\end{document}